\documentclass{article}

\usepackage[final]{unireps_2026}

\usepackage[utf8]{inputenc} 
\usepackage[T1]{fontenc}    
\usepackage{hyperref}       
\usepackage{url}            
\usepackage{booktabs}       
\usepackage{amsfonts}       
\usepackage{nicefrac}       
\usepackage{microtype}      
\usepackage{xcolor}         

\usepackage{tikz}
\usepackage{titletoc}
\usepackage{amsmath}
\usepackage{amsthm}
\usepackage{hyperref}
\usepackage{cleveref}
\usepackage{subcaption}

\usepackage{amsmath,amsfonts,bm}
\usepackage{amssymb}
\usepackage{mathtools}
\usepackage{amsthm}
\usepackage{thm-restate}

\makeatletter
\@ifundefined{newcounteralias}{}{%
  \renewcommand\thmt@autorefsetup{%
    \@xa\def\csname\thmt@envname autorefname\@xa\endcsname\@xa{\thmt@thmname}%
  }%
}
\makeatother

\usepackage{bbm}
\usepackage{tikz}
\usetikzlibrary{shapes.misc}

\theoremstyle{plain}
\newtheorem{theorem}{Theorem}[section]
\newtheorem{proposition}[theorem]{Proposition}
\newtheorem{lemma}[theorem]{Lemma}
\newtheorem{corollary}[theorem]{Corollary}

\theoremstyle{definition}
\newtheorem{definition}[theorem]{Definition}
\newtheorem{assumption}[theorem]{Assumption}
\newtheorem{example}[theorem]{Example} 
\theoremstyle{remark}
\newtheorem{remark}[theorem]{Remark}

\newcommand{\E}{\mathbb{E}}

\newcommand{\R}{\mathbb{R}}

\definecolor{mydarkblue}{rgb}{0,0.08,0.45}

\newcommand{\Bin}{\mathrm{Bin}}

\def\1{\bm{1}}

\def\vzero{{\bm{0}}}
\def\vone{{\bm{1}}}

\def\va{{\bm{a}}}
\def\vb{{\bm{b}}}

\def\ve{{\bm{e}}}

\def\vs{{\bm{s}}}
\def\vt{{\bm{t}}}
\def\vu{{\bm{u}}}
\def\vv{{\bm{v}}}
\def\vw{{\bm{w}}}
\def\vx{{\bm{x}}}

\def\vz{{\bm{z}}}

\def\mI{{\bm{I}}}

\def\mM{{\bm{M}}}

\def\mW{{\bm{W}}}

\DeclareMathAlphabet{\mathsfit}{\encodingdefault}{\sfdefault}{m}{sl}
\SetMathAlphabet{\mathsfit}{bold}{\encodingdefault}{\sfdefault}{bx}{n}

\def\gX{{\mathcal{X}}}

\hypersetup{colorlinks=true,linkcolor=mydarkblue,citecolor=mydarkblue,urlcolor=mydarkblue,
  pdftitle={Compositional Generalization with Linear Additive Energy Models},
  pdfauthor={Anonymous Authors}}
\newcommand{\cube}{\{0,1\}^{k}}
\newcommand{\hW}{\widehat{\mW}}

\newcommand{\hz}{\widehat{\vz}}
\newcommand{\hA}{\widehat{A}}
\newcommand{\hp}{\widehat{p}}

\newcommand{\DAff}{\operatorname{DAff}}
\DeclareMathOperator{\rank}{rank}
\DeclareMathOperator{\Unif}{Unif}
\DeclareMathOperator{\im}{im}
\newcommand{\Prob}{\mathbb{P}}

\theoremstyle{definition}
\newtheorem{paperassumption}{Assumption}
\theoremstyle{plain}
\newtheorem{maintheorem}{Theorem}
\newtheorem{mainproposition}{Proposition}
\crefname{maintheorem}{Theorem}{Theorems}
\crefname{mainproposition}{Proposition}{Propositions}
\crefname{paperassumption}{Assumption}{Assumptions}

\title{Unsupervised Compositional Generalization with Linear Additive Energy Models}

\author{Julia Kostin$^{1}$ 
\quad
Sébastien Lachapelle$^{2}$
\quad
Fanny Yang$^{1}$
\quad
Ioannis Mitliagkas$^{3}$
\quad
Divyat Mahajan$^{3}$ 
\AND
\textnormal{$^{1}$ETH Zurich}
\quad
\textnormal{$^{2}$LawZero} 
\quad
\textnormal{$^{3}$Mila, Université de Montréal} 
}

\begin{document}

\maketitle

\begin{abstract}
Can a model learn to recombine $k$ latent binary attributes when neither their labels nor all $2^k$ of their combinations are observed?
Motivated by recent work using additive energy distributions (AEDs) to represent and compose visual concepts, we provide novel theoretical results for when such compositional structure is identifiable from unlabeled data. 
Specifically, we study AEDs with latent binary attributes and energies linear in the observations. 
Assuming that the energy difference vectors are linearly independent, we show that, when all combinations of attributes are observed, exact fitting of the unlabeled data marginal $p(\vx)$ identifies the attributes up to permutation and independent bit flips. 
Next, we consider a harder task of compositional generalization, in which a mixture of an unknown \emph{subset} of all groups is observed. 
We characterize the geometry of such partial supports which enable disentanglement of attributes, and thus Cartesian-product extrapolation. 
We further show existence of small ``good'' supports that satisfy this geometry, as well as  ``bad'' supports of size $\Theta(2^k)$ on which disentanglement still fails. 
When the partial support is formed from $\mathcal{O}(k)$ uniformly drawn groups, we show that both disentanglement and Cartesian-product extrapolation hold with high  probability.
\end{abstract}

\vspace{-10pt}
\section{Introduction}
Humans can readily understand and imagine novel combinations of familiar attributes \citep{lake2017}.
This ability, known as \emph{compositional generalization}, remains a challenge even for modern machine learning models, as training data often only cover a small fraction of the exponentially many attribute combinations. 
For instance, text-to-image models struggle to generate images
combining multiple visual concepts~\citep{wu2024conceptmix},
while world models often fail to accurately predict future
states for tasks involving unseen combinations of states
and actions~\citep{zhou2024}.

\begin{figure}[t]
    \centering
        \includegraphics[scale=0.2]{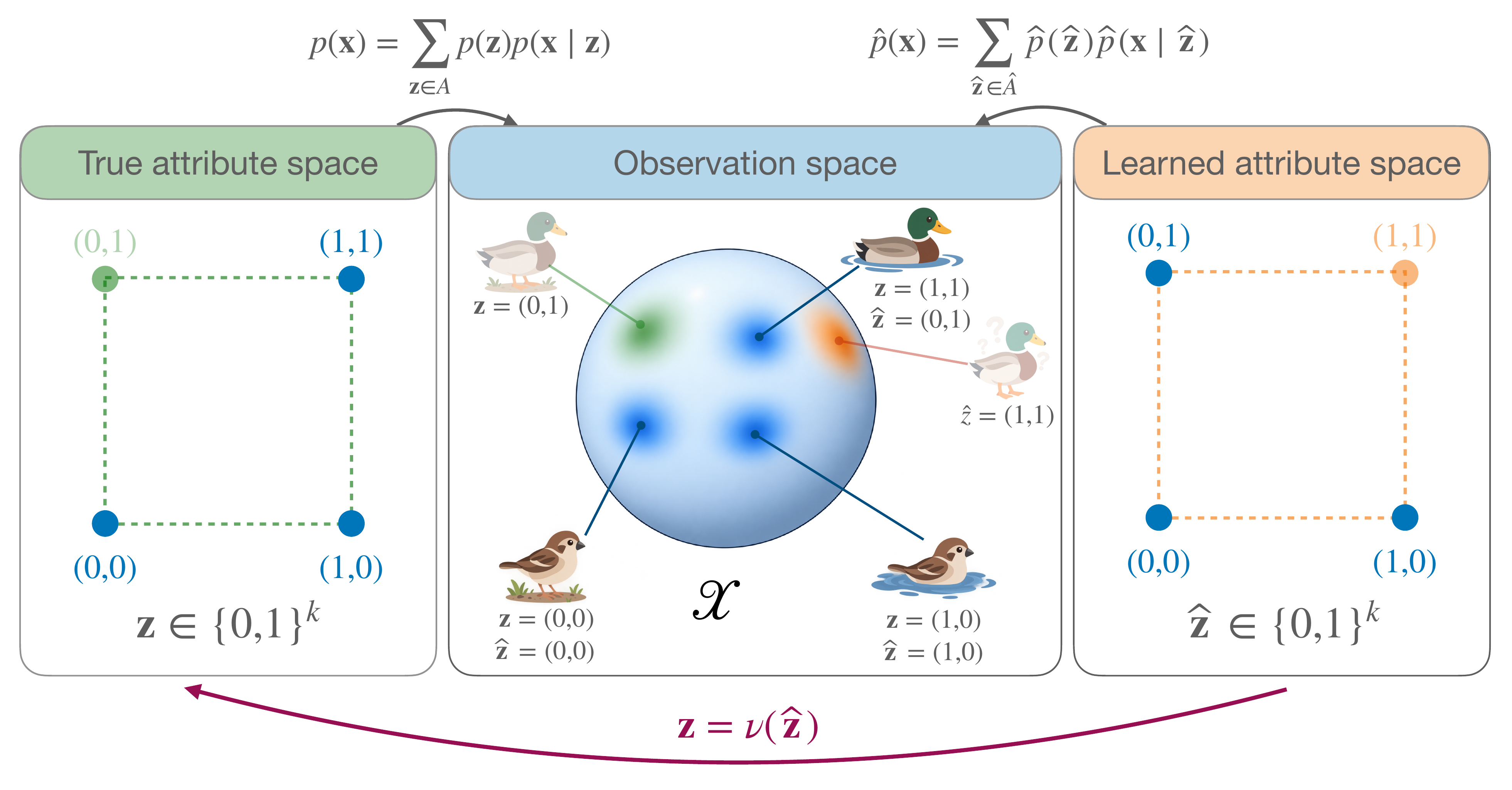}
    \caption{Compositional generalization without attribute labels. The ground-truth attribute space (left) with $3$ observed groups (blue) induces the observed distribution $p(\vx)$ (center, blue) via an additive energy model. The true unobserved group ($(0,1)$, waterbirds on land) is depicted in green. We learn a \emph{different} additive energy model on a \emph{learned} attribute space (right) which induces the same marginal $\hat p(\vx)$ with $3$ observed groups. However, in general, there is no guarantee that the extrapolated group using the learned model (orange) coincides with the true unseen group (green). For this guarantee, we need to establish that the mapping $\nu$ (purple) between the learned and true groups correctly identifies the attributes up to permutation and bit flip.}\label{fig:comp-gen-waterbirds}
\end{figure}

Consider a setting where each observation $\vx$
(e.g., an image) is accompanied with its attribute vector $\vz = (z_1,\dots,z_k)$ (e.g., ``waterbird'' and
``land''~\citep{sagawa2020distributionally};
see \Cref{fig:comp-gen-waterbirds}).
With access to these attribute labels, under suitable assumptions, one can recombine the distributions of observed groups to extrapolate to, and sample from, the distributions of \emph{unseen} groups~\citep{wiedemer2023principles,mahajan2025compositional}.
In the absence of attribute labels, however, the learner faces two challenges: identifying the mixture components $p(\vx \mid \vz)$ from the marginal distribution $p(\vx) = \sum_{\vz} p(\vz) p(\vx \mid \vz)$, and recovering the underlying attribute vectors $\vz$ associated with the observations~\citep{brady2023objects,lachapelle2023additive}.
Crucially, even perfect identification of the mixture components does not guarantee that the underlying attributes are \emph{disentangled}, and can thus lead to compositional generalization failures (\Cref{fig:comp-gen-waterbirds}).

In this work, we study the problem of attribute disentanglement and compositional generalization in the absence of attribute labels (unsupervised setting) for \emph{discrete} binary attributes under a linear additive energy model. Additive energies and score functions have been successfully used to learn reusable visual concepts and compose them in novel configurations~\citep{du2021comet, wang2023concept}, but existing work does not provide theoretical guarantees when the underlying latent attributes are identifiable from unlabeled data (cf. \Cref{app:related-work} for related work). To the best of our knowledge, we provide novel theoretical guarantees for this joint identification-and-extrapolation problem in additive energy models from the observed marginal data distribution alone.

\textbf{Contributions.}

\begin{itemize}
    \item First, we show that when all groups, i.e., possible combinations of attributes, are observed, matching the marginal data distribution $p(\vx)$ enables \emph{disentanglement}, i.e. identifies each attribute up to permutation and bit flip.
    \item Next, we study the \emph{partial support} setting in which not all combinations of attributes are observed at training time. In contrast to the supervised case, we illustrate how without access to attribute labels, a model can fit every observed group exactly and still extrapolate incorrectly (\Cref{sec:affine}). We establish tight geometric conditions which enable disentanglement and extrapolation in the partial support setting. Our condition requires that the partial support sufficiently restricts every affine function that is binary on it, i.e., the support is sufficiently \emph{rigid}. 
    \item We show that a uniformly sampled partial support of size $\mathcal{O}(k)$ satisfies these conditions with high probability and thus suffices for disentanglement and extrapolation to every unseen group. We further show that there exist fixed worst-case supports of size ${\Theta}(2^k)$ under which extrapolation still fails. 
\end{itemize}

\section{Problem setup}\label{sec:setting}
Let $\vx\in\gX \subseteq \R^d$ denote a $d$-dimensional observation (e.g., an image or its fixed embedding), where $\gX$ is compact with a non-empty interior, and let $\vz = (z_1, \dots, z_k) \in\cube$ denote the latent vector of binary attributes with $z_i = 1$ if the $i$th attribute is present, and $z_i = 0$ when it is absent. We call each attribute combination $\vz$ a \emph{group}.

\begin{paperassumption}[Data-generating process]\label{ass:model}
The data follows a mixture of linear additive energy distributions (linear AEDs), 
\begin{equation}\label{eq:true-model}
  p(\vx)=\sum_{\vz\in A}p(\vz)p(\vx\mid\vz), \qquad p(\vx\mid\vz)=\frac{1}{Z(\vz)}\
 \! \exp \left(-\sum_{i=1}^k\langle\vw_{i,z_i},\vx\rangle\right)\,,
\end{equation}
where $\vw_{i,0}, \vw_{i,1} \in \R^d$ are the energy vectors corresponding to the two possible states of the attribute $i$, and $Z(\vz) := \int_\gX \exp\!\left(-\sum_{i=1}^k\langle\vw_{i,z_i},\vx\rangle\right) d\vx$ is the finite normalizing constant. We denote by $A \coloneqq \{ \vz \in \{0,1\}^k: p(\vz) > 0 \}$ the group \emph{support}, i.e. the set of all attribute combinations sampled with non-zero probability. We assume that neither $\vz$ nor $A$ is observed: the learner only has access to the marginal $p(\vx)$ (e.g., the distribution of image embeddings with no concept annotations). 
\end{paperassumption}
\begin{paperassumption}[Linear independence]\label{ass:rank}
The energy differences $\Delta \vw_i \coloneqq \vw_{i,1}-\vw_{i,0}, \: i=1,\dots,k$, are linearly independent.
\end{paperassumption}
\vspace{-5pt}
Intuitively, switching one attribute (e.g., ``landbird'' to ``waterbird'') cannot be mimicked in distribution by switching a combination of other attributes. Note that \Cref{ass:rank} implies $k \leq d$. 
\vspace{-5pt}
\paragraph{Exact linear AED learners.}
We consider a class of population-level learners that fit $p(\vx)$ with a linear AED $\hp(\vx)$ of the same form \eqref{eq:true-model}, but with its own support $\hA$, group weights $\hp(\hz) > 0$ on $\hA$, and energy vectors $\widehat{\vw}_{i,0}, \widehat{\vw}_{i,1}$.\footnote{For simplicity, we assume that the learner knows $k$. This comes without loss of generality, since under our model, $k$ is identifiable from $p(\vx)$ under \Cref{ass:basis}.} These learned quantities need not apriori be related to the true ones, and we do not impose \Cref{ass:rank} on the learner. We call $\hp$ an \emph{exact} learner if $\hp(\vx)=p(\vx)$ almost everywhere. 
\vspace{-5pt}
\paragraph{Disentanglement and extrapolation objectives.} First, note that fitting $p(\vx)$ exactly does not necessarily imply that the learned groups $\hz$ correspond to the true attributes up to relabeling. Moreover, if $\hA \subsetneq \cube$, it is unclear whether the distribution $\hp( \cdot \mid \hz)$ of a \emph{new combination of learned attributes} $\hz \notin \hA$ will correspond to the distribution of a combination of \emph{true} attributes. To show these, we need to achieve two objectives: \emph{disentanglement} and \emph{extrapolation}. Informally, we want to show that the learned attributes correspond to the true  attributes up to arbitrary reshuffling of the coordinates and flip of the two attribute states $0$ and $1$. Formally, we call a correspondence $\nu: \{0,1\}^k \rightarrow \{0,1\}^k$ from the learned groups $\hz$ to the true groups $\vz$ a \emph{disentangled map} if it is formed by a permutation $\pi$ of $\{1,\ldots,k\}$ and a set of functions $\tau_i(t)=t$ or $\tau_i(t)=1-t$ for $i=1,\dots,k$ such that
\begin{equation}\label{eq:map}
 \nu(\hz)_{\pi(i)}=\tau_i(\hat z_i),\qquad i=1,\ldots,k.
\end{equation}
Our goal is to show that any correspondence between the learned and true groups that matches their conditionals is a disentangled map. Note that only $k!\cdot 2^k$ out of the $(2^k)!$ bijections $\{0,1\}^k \to \{0,1\}^k$ are disentangled maps. Later, we show how identification of attributes up to a disentangled map enables extrapolation to distributions of unseen groups, i.e., the goal of \emph{compositional generalization}.

\section{Identification with full support}\label{sec:full}
We first consider the case where all groups are present in the training distribution.
\begin{paperassumption}[Full group support]\label{ass:full}
$A=\cube$, or equivalently $p(\vz)>0$ for every $\vz\in\cube$.
\end{paperassumption}
\begin{maintheorem}[Full-support disentanglement]\label{thm:full}
Under Assumptions~\ref{ass:model}--\ref{ass:full}, let $\hp$ be a learned linear AED such that $\hp(\vx) = p(\vx)$ a.e. Then $\hA=\cube$ and there is a disentangled map $\nu$ as in~\eqref{eq:map} such that, for every $\hz\in\cube$,
\begin{equation}\label{eq:identification}
 \hp(\vx\mid\hz)=p(\vx\mid\nu(\hz)),\qquad
 \hp({\hz})= p_{\nu(\hz)},\ \text{and}\ \ 
 \Delta\widehat{\vw}_i=\pm\Delta\vw_{\pi(i)}.
\end{equation}
\end{maintheorem}
We prove \Cref{thm:full} in \Cref{sec:demixing} and \Cref{app:proof-one}. In \Cref{sec:demixing}, we show how, due to standard mixture identifiability results \citep{yakowitz1968identifiability}, equality of the marginals identifies the observed mixture components up to a permutation, and thus the groups up to a bijection $\nu: \{0,1\}^k \rightarrow \{0,1\}^k$. The rest of the proof (\Cref{app:proof-one}) is devoted to showing that $\nu$ is in fact a disentangled map, for which we compare pairs of learned groups differing only in one attribute $i$, and show how bijectivity forces their images under $\nu$ to also differ in exactly one attribute, yielding~\eqref{eq:map}.
\section{Identification and extrapolation with partial support}\label{sec:partial}
Our main setting of interest is \emph{partial support}, i.e. observation of only a strict subset $A \subsetneq \{0,1\}^k$ of all groups. Again, a bijection between the learned and true supports does not yet imply that we are able to disentangle the attributes and extrapolate to conditionals of new groups. We first show that the bijection between $A$ and $\hat A$ is an \emph{affine correspondence}, which extends to unseen groups. 
This correspondence disentangles the attributes if and only if it also maps the unseen part of the binary cube to the binary cube (Section~\ref{sec:affine} and \Cref{sec:general-criteria} for the converse). This condition, which we call \emph{rigidity}, cannot be guaranteed by the size of the support alone: in \Cref{sec:affine} we describe worst-case non-rigid supports of size $\Theta(2^k)$. However, if the support is sampled randomly and uniformly,  $\mathcal{O}(k)$ groups suffice for rigidity, and thus disentanglement and extrapolation, with high probability (Section~\ref{sec:random}). 
\begin{figure}[t]
  \centering
\definecolor{truecol}{HTML}{2166AC}
\definecolor{learncol}{HTML}{C8501A}
\tikzset{
  rigidfig/.style={x={(1.35cm,0cm)}, y={(-0.50cm,0.38cm)}, z={(0cm,1.35cm)}, line cap=round, font=\scriptsize},
  obs/.style={circle, fill=black, inner sep=1.5pt},
  tru/.style={circle, draw=truecol, fill=white, line width=0.7pt, inner sep=1.4pt},
  lrn/.style={cross out, draw=learncol, line width=0.9pt, inner sep=1.8pt, minimum size=4pt},
  eobs/.style={black, line width=0.5pt},
  etru/.style={truecol, dashed, line width=0.5pt},
  elrn/.style={learncol, densely dotted, line width=0.7pt},
}
\begin{tikzpicture}[rigidfig]
  \begin{scope}
    \foreach \a/\b in {{1,0,0}/{1,1,0}, {0,1,0}/{1,1,0}, {1,0,0}/{1,0,1}, {0,0,1}/{1,0,1},
                       {0,1,0}/{0,1,1}, {0,0,1}/{0,1,1}, {1,1,0}/{1,1,1}, {1,0,1}/{1,1,1}, {0,1,1}/{1,1,1}}
      \draw[etru] (\a) -- (\b);
    \foreach \a/\b in {{0,0,0}/{1,0,0}, {0,0,0}/{0,1,0}, {0,0,0}/{0,0,1}}
      \draw[eobs] (\a) -- (\b);
    \node[tru] at (1,1,0) {}; \node[tru] at (1,0,1) {}; \node[tru] at (0,1,1) {};
    \node[obs,label={[label distance=-2pt]below left:$000$}]  at (0,0,0) {};
    \node[obs,label={[label distance=-2pt]below right:$100$}] at (1,0,0) {};
    \node[obs,label={[label distance=-2pt]left:$010$}]        at (0,1,0) {};
    \node[obs,label={[label distance=-2pt]below right:$001$}] at (0,0,1) {};
    \node[obs,label={[label distance=-2pt]above right:$111$}] at (1,1,1) {};
    \node[anchor=north, align=center, font=\footnotesize] at (0.32,0,-0.40)
      {(a) Smallest rigid support $A^{*}$};
  \end{scope}
  \begin{scope}[shift={(3.25,0,0)}]
    \fill[black, opacity=0.07] (0,0,0) -- (1,1,0) -- (1,1,1) -- (0,0,1) -- cycle;
    \fill[black, opacity=0.07] (1,0,0) -- (2,1,0) -- (2,1,1) -- (1,0,1) -- cycle;
    \foreach \a/\b in {{0,0,0}/{0,1,0}, {0,1,0}/{1,1,0}, {0,1,0}/{0,1,1}, {0,0,1}/{0,1,1}, {0,1,1}/{1,1,1}}
      \draw[etru] (\a) -- (\b);
    \foreach \a/\b in {{1,0,0}/{2,1,0}, {1,1,0}/{2,1,0}, {1,0,1}/{2,1,1}, {1,1,1}/{2,1,1}, {2,1,0}/{2,1,1}}
      \draw[elrn] (\a) -- (\b);
    \foreach \a/\b in {{0,0,0}/{1,0,0}, {1,0,0}/{1,1,0}, {0,0,0}/{0,0,1}, {1,0,0}/{1,0,1},
                       {1,1,0}/{1,1,1}, {0,0,1}/{1,0,1}, {1,0,1}/{1,1,1}, {0,0,0}/{1,1,0}, {0,0,1}/{1,1,1}}
      \draw[eobs] (\a) -- (\b);
    \node[tru,label={[label distance=-2pt,text=truecol]left:$010$}] at (0,1,0) {};
    \node[tru,label={[label distance=-2pt,text=truecol]left:$011$}] at (0,1,1) {};
    \node[lrn,label={[label distance=-1pt,text=learncol]right:$(2,1,0)$}] at (2,1,0) {};
    \node[lrn,label={[label distance=-1pt,text=learncol]right:$(2,1,1)$}] at (2,1,1) {};
    \node[obs,label={[label distance=-2pt]below left:$000$}]  at (0,0,0) {};
    \node[obs,label={[label distance=-2pt]below right:$100$}] at (1,0,0) {};
    \node[obs] at (1,1,0) {};
    \node[obs,label={[label distance=-2pt]below right:$001$}] at (0,0,1) {};
    \node[obs] at (1,0,1) {};
    \node[obs,label={[label distance=-2pt]above:$111$}]       at (1,1,1) {};
    \node[font=\scriptsize] at (0.5,0.5,0.40) {$f=0$};
    \node[font=\scriptsize] at (1.5,0.5,0.40) {$f=1$};
    \node[anchor=north, align=center, font=\footnotesize] at (0.85,0,-0.40)
      {(b) Largest non-rigid support $A_{12}$};
  \end{scope}
  \begin{scope}[shift={(6.35,0,0)}, font=\footnotesize]
    \node[obs] at (0,0,1.00) {};  \node[anchor=west] at (0.12,0,1.00) {observed group};
    \node[tru] at (0,0,0.66) {};  \node[anchor=west,text=truecol] at (0.12,0,0.66) {true unseen group};
    \node[lrn] at (0,0,0.32) {};  \node[anchor=west,text=learncol] at (0.12,0,0.32) {learned unseen group};
  \end{scope}
\end{tikzpicture}
  \caption{Rigid and non-rigid supports for $k=3$. (a) Best-case (smallest) rigid support $A^*$ of size $k+2=5$. (b) Worst-case (largest) non-rigid support $A_{12}$ of size $\frac{3}{4}2^k = 6$.}
  \label{fig:rigid}
\end{figure}
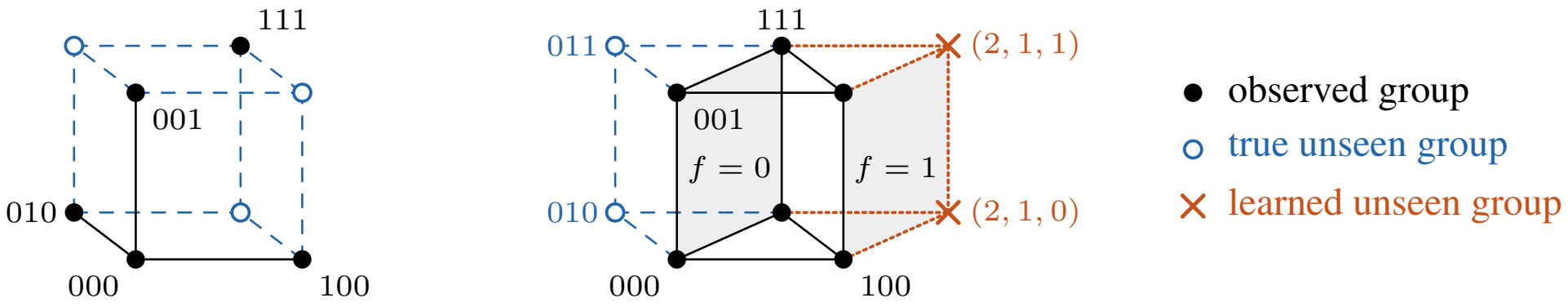
\subsection{When does a partial support enable disentanglement and extrapolation?}\label{sec:affine}
For the rest of the section, we make an assumption on the diversity of observed groups included in the observed partial support $A$:
\begin{paperassumption}[Support affinely spans $\R^k$]\label{ass:basis}
The support $A \subseteq \{0,1\}^k$ contains an affine basis, i.e., 
there exist $\vz^{(0)},\ldots,\vz^{(k)}\in A$ such that $\vz^{(1)}-\vz^{(0)},\ldots,\vz^{(k)}-\vz^{(0)}$ are linearly independent.
\end{paperassumption}
First note that \Cref{ass:model,ass:rank,ass:basis} alone \emph{do not} suffice for disentanglement: to see this, consider data generated by a toy linear AED with $k=d=2$, $\vw_{1,0}=\vw_{2,0}=0$,  $\Delta \vw_1 = (1,0)$, $\Delta \vw_2 = (0,1)$, and $A = \{00,10,11\}$ (with $p(\vz) = 1/3$ for all groups). We fit the data via the linear AED with $\widehat{\vw}_{1,0}=\widehat{\vw}_{2,0}=0$, $\Delta \widehat{\vw}_1 = (1,0), \Delta \widehat{\vw}_2 = (1,1)$, and $\hA = \{00,10,01\}$ (with all $\widehat{p}({\hz}) = 1/3$). It is evident that $p(\vx) = \hp(\vx)$, and $A$ satisfies \Cref{ass:basis}, however, the map between $A$ and $\hA$ that matches the conditionals is not disentangled, and the conditionals of the unseen groups $\vz = (0,1)$ and $\hz = (1,1)$ do not coincide – in other words, the learned model extrapolates incorrectly (cf. also  \Cref{fig:comp-gen-waterbirds} and \Cref{app:counterexample}). 

The following proposition provides a general characterization of when a given support $A$ enables disentanglement:
\begin{mainproposition}[Affine correspondence and extrapolation]
\label{prop:affine}
Under Assumptions~\ref{ass:model}, \ref{ass:rank},
and~\ref{ass:basis}, let a learned linear AED 
satisfy $\hp(\vx)=p(\vx)$ almost everywhere.
There is a unique invertible affine map $T:\R^k\to\R^k$ with
$T(\hA)=A$ s.t. for all $\hz \in \hA$, we have $\widehat{p}(\vx \mid \hz) = p(\vx \mid T(\hz))$ and $\widehat{p}({\hz})=p({T(\hz)})$. Further, for $\hz \in \cube \setminus \hA$, 
the learned conditional $\hp(\cdot\mid\hz)$ is the conditional of a true group if and only if $T(\hz)\in\cube$, in which case $\hp(\cdot\mid\hz)=p(\cdot\mid T(\hz))$.
\end{mainproposition}
We prove the proposition in \Cref{app:transport}. \Cref{prop:affine} offers a characterization of support geometries which enable extrapolation: the learner extrapolates correctly to an unseen group $\hz$ if and only if $T$ maps $\hz$ back into the cube. Further, the learner is disentangled if and only if $T$ preserves the cube, since every invertible affine map with $T(\cube) \subseteq \{0,1\}^k$ is a permutation with bit flips (cf. \Cref{cor:cube-preserving}). In particular, correct extrapolation is impossible without disentanglement, and success or failure of both objectives depends on the geometry of the support $A$ alone. This motivates the following definition: 
\begin{definition}[Rigid support]\label{def:rigid-support}
    A set $A \subseteq \cube$ is rigid if every affine function $f: \R^k \to \R$ with $f(A) \subseteq \{0,1\}$ also satisfies $f(\cube) \subseteq \{0,1\}$. 
\end{definition}
In \Cref{app:rigidity}, we show that rigidity is both necessary and sufficient for disentanglement and extrapolation: if $A$ is rigid, then every exact learner is disentangled, and if $A$ is not rigid, there exists at least one exact learner that fails to match all conditionals $p(\cdot \mid \vz)$ of the unseen groups.  We give a numerical illustration in Appendix~\ref{app:simulations}.
\begin{remark}[Best-case and worst-case supports]
    \Cref{def:rigid-support} raises a natural question: can rigidity be guaranteed by the size of an affinely spanning  support? In \Cref{app:det-small}, we show that the smallest rigid support consists of $k+2$ groups, an example being $A^\star = \{\bm{0}, \ve_1,\dots,\ve_k,\bm{1} \}$. On the other hand, there exists a support of size $3 \cdot 2^{k-2}$ which contains an affine basis, but is not rigid (cf. \Cref{app:det-adversarial}). Finally, every set of more than $3 \cdot 2^{k-2}$ groups is rigid. Thus, the size of the support alone does not suffice to certify its rigidity unless an exponential number of groups is observed. This is in contrast to compositional generalization with observed labels \citep{mahajan2025compositional}, where any $k+1$ groups that form an affine basis suffice for extrapolation.
\end{remark}
\begin{remark}[Disentanglement and extrapolation under orthogonality]
    So far, in our examples of incorrect extrapolation, such as \Cref{fig:rigid}, the non-disentangled learners constructed shears of the true model (such as $\Delta \widehat \vw_2 = \Delta \vw_1 + \Delta \vw_2$), which do not preserve orthogonality. This motivates restricting both the model and the learner to orthogonal energy differences. Assume that the true energy differences are given by $\Delta \vw_i = s_i \vu_i$, where $\vu_1,\dots,\vu_k$ is an orthonormal basis and $\vs = (s_1,\dots,s_k)$ the vector of corresponding norms. In \Cref{app:det-orthogonal}, we show, for generic norms $\vs$, that \emph{any} $k+1$ affinely spanning groups suffice for disentanglement and extrapolation. Orthogonality is needed not only as a property of the data, but as an inductive bias for the \emph{learner} itself. Our result thus supports, from an identifiability perspective, the finding that linear and orthogonal representations benefit compositional generalization \citep{uselis2026compositional}.
\end{remark}

\subsection{Disentanglement and extrapolation under randomly sampled support}\label{sec:random}
We now ask: how likely is a rigid support when randomly sampling attribute combinations? In the following result, we show how partial supports resulting from uniform sampling of groups enable successful disentanglement and extrapolation under merely $\mathcal{O}(k)$ group draws. 
\begin{maintheorem}[Random partial-support identification and extrapolation]\label{thm:random}
Let the true data-generating process satisfy \Cref{ass:model,ass:rank}. Let $0<\delta<1$. Assume the support $A$ is constructed by $m$ independent uniform draws from $\cube$. Then if $m \gtrsim k + \log(1/\delta)$, 
with probability at least $1-\delta$ over the support draws, $A$ is rigid, and thus, by \Cref{prop:affine},  every learned linear AED with $p(\vx) = \hp(\vx)$ $\vx$-a.e. admits a disentangled map and correctly extrapolates. 
\end{maintheorem}
 We prove \Cref{thm:random} with explicit constants in \Cref{app:proof-two}. We show that the first $\mathcal{O}(k)$ draws contain an affine basis with high probability, which leaves $2^{k+1}$ candidate binary functions that could break the support's rigidity. On the next $\mathcal{O}(k)$ draws, all bad candidates are eliminated with high probability. 

\section{Discussion}
For linear additive energy models with binary attributes, we showed disentanglement of underlying attributes and extrapolation to new groups in full- and partial support settings under certain geometric conditions. In the unsupervised setting, as opposed to the supervised case, this requires more than the attribute groups containing an affine basis. In the best scenario, one additional group is required,  $\mathcal{O}(k)$ random groups suffice with high probability if the group support is randomly sampled, and $\Theta(2^k)$ groups are generally required in the worst case. 

The guarantees in this paper apply to learners that have access to the population.
Extending them to finite samples, nonlinear energies and overcomplete settings, as in
sparse autoencoders \citep{cunningham2024sparse}, is left for future work. Our results require additivity of the energies per attribute, i.e., no interactions between them. However, real-world compositional structures, such as multi-object
systems in world models \citep{battaglia2016,kipf2020,nam2026anygoal}, often contain interactions
between attributes. Extending our approach to compositional models with a limited
amount of interaction, in the spirit of  \citep{brady2025interaction}, as
well as formalizing limited interaction for discrete attributes, is an exciting open
direction.



\clearpage
\section*{Acknowledgements}
We would like to thank Kartik Ahuja, Pascal Vincent, and Ahmed Mehdi Inane for helpful discussions on identification with the full support assumption. Julia Kostin acknowledges support by the SNF grant number 204439.  Ioannis Mitliagkas acknowledges support by an NSERC Discovery grant (RGPIN-2019-06512), and Canada CIFAR AI chair. Divyat Mahajan acknowledges support via FRQNT doctoral scholarship (\url{https://doi.org/10.69777/354785}) for his graduate studies.
\bibliographystyle{plainnat}
\bibliography{references}
\clearpage
\appendix
\clearpage
\section*{Appendix}
\startcontents[appendix]
\printcontents[appendix]{}{1}{\setcounter{tocdepth}{2}}
\clearpage
\section{Related work}\label{app:related-work}
\paragraph{Compositional generalization with autoencoders.}

Compositional generalization is desirable because it allows a model to reuse learned knowledge to extrapolate to novel combinations absent from its training data. 
However, identifying latent factors, or attributes, from the training distribution does not determine how a model behaves on unseen combinations: an unrestricted decoder can fit the observed combinations and differ elsewhere. Guarantees must therefore restrict the function that composes the factors. \citet{dong2022extrapolation} prove extrapolation for additive predictors $f(\vz)=\sum_i f_i(z_i)$ under covariance or support-connectivity conditions, and \citet{wiedemer2023principles} extend this to a known composition function $f(\vz)=C(\phi_1(z_1),\ldots,\phi_k(z_k))$. In both works, the attributes are observed. When they are latent, they are not identifiable without inductive biases \citep{locatello2019challenging}. \citet{brady2023objects} identify object slots of invertible generators in which each output coordinate depends locally on at most one slot, and \citet{lachapelle2023additive} identify the latent blocks of additive decoders and prove extrapolation to the Cartesian-product extension of the training support. \citet{wiedemer2024objects} add a compositional-consistency condition so that the encoder, not only the decoder, generalizes, and \citet{brady2025interaction} relax additivity to interaction asymmetry, which permits limited cross-slot interactions. These results concern \emph{continuous} latent factors and deterministic decoders. In contrast, we study discrete attributes and stochastic decoders, where the latent factors must be recovered from a mixture distribution.

\paragraph{Compositional generalization with energy-based models.}
Energy-based models place compositional structure in the conditional distribution: multiplying attribute densities adds their energies~\citep{hinton2002poe}. \citet{du2020compositional} use this to generate images satisfying conjunctions of concepts, and \citet{liu2022composable} transfer it to diffusion models. \citet{du2023reduce} show that summing scores within reverse diffusion need not sample the intended product distribution and propose MCMC alternatives, and \citet{wang2023concept} show that, under causal separability, conditional scores decompose additively into concept subspaces. Without labels, COMET \citep{du2021comet} and Decomp Diffusion \citep{su2024decomp} learn energy or denoising components from unlabeled images and recombine them, giving empirical evidence for reusable factors but no theoretical guarantee. \citet{wang2025disentangle} prove disentanglement guarantees for diffusion models given partial supervision or multiple views. In contrast, we study compositional generalization without auxiliary information, from the unlabeled marginal alone.

Closest to our work, \citet{mahajan2025compositional} study additive energy distributions with observed discrete attributes and possibly nonlinear energies, and show that agreement on the training groups extends to their discrete affine hull. For binary attributes, this hull is the whole cube as soon as the training groups contain an affine basis (\Cref{rem:crm}). In our work, we consider an unsupervised setting in which there is no access to attribute labels. Learned groups must then first be matched to true ones, and an affine basis no longer suffices: at least $k+2$ groups are always necessary, and adversarial supports of $3\cdot 2^{k-2}$ groups still fail (\Cref{app:det-small,app:det-adversarial}).

\paragraph{Compositional generalization with linear and orthogonal representations.} \citet{uselis2025scaling} find that compositional generalization in vision models is driven by the diversity of observed combinations rather than data scale, and prove that linearly factored representations generalize from few observed combinations.
\citet{uselis2026compositional} show that, under standard training, compositional generalization requires linear and orthogonal representations, and find partial, near-orthogonal linear factorization in vision model embeddings. Our linear energies are a probabilistic analogue of such linear structure, and our results for orthogonal energy differences (\Cref{app:det-orthogonal}) provide additional evidence for the use of linearity and orthogonality for composition. 

\paragraph{Causal representation learning.} 

Classical results in nonlinear ICA establish that latent variables are generally not identifiable from the observational distribution alone under unrestricted nonlinear mixing~\citep{hyvarinen1999nonlinear, locatello2019challenging}. Much of the subsequent literature has focused on establishing identifiability guarantees for continuous latent variables, either by imposing structural assumptions on the mixing functions~\citep{gresele2021independent, moran2022identifiable,buchholz2022function} or latent distributions~\citep{wang2022desiderata, lachapelle2022disentanglement}, and by leveraging auxiliary information such as temporal structure~\citep{hyvarinen2019nonlinear, CITRIS, lachapelle2022partial}, class labels~\citep{roeder2021linear, ahuja2022towards, lachapelle2023synergies}, paired samples~\citep{locatello2020weakly, vonkugelgen2021selfsupervised, brehmer2022weakly}, and interventional data~\citep{ahuja2023interventional, zhang2024identifiability, von2023nonparametric}.

For discrete causal representation learning,~\citet{barin2024identifiability} establish identifiability of quantized representations of continuous latent factors under assumptions on density discontinuities, without directly addressing the identification of discrete latent variables. Towards this, \citet{kong2024learning} establish identification of discrete latent variables and their hierarchical causal structure using an invertible nonlinear decoder, under full-support assumptions on the latent distribution, and conditions ensuring that individual latent variables have distinguishable effects on observations. More recently, \citet{zhang2026discrete} identify discrete latent causal structures from observational data, assuming full support of the latent distribution and conditional independence of observations given the latent variables. In contrast, we study identifiability of binary latent attributes under linear additive energy distributions, while allowing arbitrary latent distributions with partial support.  We thus advance discrete causal representation learning by providing joint theoretical guarantees for identification of discrete latent attributes, and extrapolation to previously unseen attribute combinations from unlabeled observations.

Finally, another related work in terms of our model class, \citet{khemakhem2020ice} establish identifiability guarantees for a family of conditional energy-based models, which incorporates additive energy distributions. However, their results concern identifiability of continuous learned representations given observed conditioning variables, whereas we identify discrete latent attributes without any auxiliary information, and also establish extrapolation guarantees for unseen attribute combinations.

\paragraph{Mixture identifiability and binary factorization.}
A family of distributions generates identifiable finite mixtures exactly when it is linearly independent \citep{yakowitz1968identifiability}. Identifying the components, however, only matches learned and true groups up to an arbitrary bijection. Our question is when this bijection respects the attribute structure. Once the component energy vectors are known, recovering the energy differences and the groups is related to factorizing a matrix into a binary and a real factor \citep{slawski2013,kueng2019}. Binary latent attributes are also central to restricted latent class models, whose identifiability conditions depend on a prespecified design matrix linking attributes to responses \citep{xu2017identifiability,gu2020partial}. In our setting this structure is unknown. We ask which sets of observed groups force every exact fit to be disentangled, so that it also extends correctly to unobserved groups.

\clearpage
\section{Mixture identifiability}\label{sec:demixing}
The goal of this section is to show that, under appropriate assumptions, marginal equality of two additive energy models (the true and the learned one) implies a one-to-one correspondence of their conditionals $p(\vx \mid \vz)$ and $\widehat p(\vx \mid \hz)$. Thus, we show that there is a bijection between the true attribute support $A \subseteq \{0,1\}^k$ and the learned support $\widehat A \subseteq \{0,1\}^k$, in particular, we have $| A | = | \widehat A|$. 

\textbf{Notation.} It is useful to collect the energy vectors into the affine map
\begin{equation}\label{eq:affine-notation}
 F(\vz):=\sum_i\vw_{i,z_i}=\vw_0+\mW\vz,\qquad
 \vw_0:=\sum_i\vw_{i,0},\qquad
 \mW:=[\Delta\vw_1,\ldots,\Delta\vw_k].
\end{equation}
The expression $F(\vz)=\vw_0+\mW\vz$ also defines $F$ on $\R^k$. We use the analogous notation $\widehat F$, $\widehat{\vw}_0$, and $\hW$ for the learned model. By \Cref{ass:rank}, we have $\rank(\mW)=k$, so $F$ is injective on $\R^k$. We do not initially assume that $\hW$ has full rank.

For any vector $\va\in\R^d$, define
\begin{equation}\label{eq:component-family}
 f_{\va}(\vx):=\frac{e^{-\langle\va,\vx\rangle}}{C(\va)},\qquad
 C(\va):=\int_{\gX}e^{-\langle\va,\vx\rangle}\,d\vx.
\end{equation}
Since $\gX$ is compact and the integrand is continuous, we have $0<C(\va)<\infty$ for every $\va$. The true and learned group conditionals are $p(\cdot \mid \vz) = f_{F(\vz)}$ and $ \widehat p(\cdot \mid \hz) =  f_{\widehat F(\hz)}$, respectively. In particular, we observe that both marginals $p(\vx)$ and $\widehat p(\vx)$ are finite mixtures of exponential distributions. 

We first show that distinct exponentials are linearly independent. 

\begin{lemma}\label{lem:exp-linear-independence}
    Let $\va_1,...,\va_M \in \R^d$ be distinct vectors and $c_1,...,c_M \in \R$. If $\sum_j c_j f_{\va_j}(x) = 0$ for almost every $\vx \in \cal X$, then $c_1 = ... = c_M = 0$.
\end{lemma}
\begin{proof}
For simplicity, we prove the result for the case that $\mathcal X$ is the unit ball in $\R^d$. The result extends to any compact set with nonempty interior by embedding a ball around any point in the interior. Let $h \coloneqq \sum_j c_j f_{\va_j}$. Since $h$ is continuous, it vanishes on the whole interior of the unit ball. We pick a vector $\vu \in \R^d$ with $\| \vu \| \leq 1$ such that $\rho_j \coloneqq \langle \va_j, \vu \rangle$ are all distinct, which is possible since the union of subspaces $\{ \vv: \langle \va_j - \va_{j'}, \vv \rangle = 0 \}$, $j \neq j'$, has measure zero. For $t \in (-1,1)$, we have
    \begin{equation*}
        0 = h(t \vu) = \sum_{j=1}^M \beta_j e^{-t \rho_j}, \quad \beta_j \coloneqq \frac{c_j}{C(\va_j)}.
    \end{equation*}
 Differentiating $n$ times at $t=0$ for $n=0,1,...,M-1$ gives equations
 \begin{equation}\label{eq:vandermonde-equations}
     \sum_{j=1}^M (-\rho_j)^n \beta_j = 0, \quad \text{for } n=0,...,M-1,
 \end{equation}
or, written in matrix form, $V \beta = 0$, where $V$ is a Vandermonde matrix generated from distinct numbers $- \rho_1,...,-\rho_M$. It is a standard fact that a Vandermonde matrix generated with distinct numbers is injective. Thus, $V$ is invertible, and it follows that $\beta = 0$. Thus, $c_j = 0$ for all $j \in \{1,...,M\}$.
\end{proof}
\Cref{lem:exp-linear-independence} implies that if $f_{\va} = f_{\va'}$ almost everywhere, then $\va = \va'$. Thus, a conditional density determines its total energy vector. Next, we apply a classical mixture identifiability result to our distribution family: 
\begin{lemma}[Identifiability of finite mixtures \citep{yakowitz1968identifiability}]\label{lem:mixture-identifiability}
    Let $\va_1,...,\va_M$ be distinct, and $\vb_1,..., \vb_N$ be distinct. Let all weights $\pi_j$ and $\widehat \pi_l$ be strictly positive. If 
    \begin{equation*}
        \sum_{j=1}^M \pi_j f_{\va_j} = \sum_{l=1}^N \widehat \pi_l f_{\vb_l} \quad \text{a.e. on } \cal X,
    \end{equation*}
then $M = N$, and there is a permutation $\sigma$ with $\vb_l= \va_{\sigma(l)}$ and $\widehat \pi_l = \pi_{\sigma(l)}$ for all $l$.
\end{lemma}
\citet{yakowitz1968identifiability} show that if a family is linearly independent over $\R$, it generates identifiable finite mixtures. In \Cref{lem:exp-linear-independence}, we show linear independence of the family implied by additive energy distributions. The result becomes apparent by direct application of \Cref{lem:exp-linear-independence} to the equality in \Cref{lem:mixture-identifiability}.
We note that \Cref{lem:mixture-identifiability} only implies that equality of marginals $p = \widehat p$ induces equality of distinct conditionals and the sums of corresponding coefficients. It does not by itself imply a bijection between the two supports. In the following lemma, we show that under our assumptions, mixture identifiability does indeed create a bijection between the true groups $A$ and the learned groups $\widehat A$:

\begin{lemma}[Bijection between groups]\label{lem:bijection-groups}
    Suppose \Cref{ass:model,ass:rank} hold and $A$ contains $k+1$ affinely independent groups (Assumption \ref{ass:basis}). If a learned linear AED  satisfies $\widehat p(\vx) = p(\vx)$ almost everywhere, then $\rank \hW = k$, $\widehat F$ is injective  on $\R^k$, and there is a unique bijection $g: \widehat A \to A$ such that, for every $\hz \in \widehat A$,
    \begin{equation}\label{eq:active}
        \widehat p(\cdot \mid \hz) = p(\cdot \mid g(\hz)), \quad \widehat p({\hz}) = p({g(\hz)}), \quad \widehat F(\hz) = F(g(\hz)).
    \end{equation}
In particular, $|\widehat A| = |A|$.
\end{lemma}
\begin{proof}
    Consider an affinely independent subset $\vz^{(0)},...,\vz^{(k)}$ of $A$. Then the differences $\vz^{(m)} -\vz^{(0)}$ span $\R^k$. Since $\mW$ is injective by \Cref{ass:rank}, the vectors $\mW (\vz^{(m)} - \vz^{(0)})$ are independent and span $\im \mW$. By equality of marginals and distinct conditionals, each $F(\vz^{(m)})$ lies in $\widehat F(\widehat A) \subseteq \widehat \vw_0 + \im \hW$. Hence, $\im \mW \subseteq \im \hW$, and thus $\rank \hW = k$.

Next, by \Cref{ass:rank}, $F$ is injective, and $\widehat F$ is injective by the above argument. Hence, $|F(A)| = |A|$, and $|\widehat F(\widehat A)| = |\widehat A|$. Since $F(A)$ and $\widehat F(\widehat A)$ coincide by identifiability of mixtures, it follows that $| A| = | \widehat A|$. Finally, we define $g \coloneqq (F \mid_A)^{-1} \circ \widehat F \mid_{\widehat A}$. It is injective and surjective by the above arguments. We therefore have
\begin{equation*}
    \widehat p(\cdot \mid \hz) = f_{\widehat F(\hz)} = f_{F(g(\hz))} = p(\cdot \mid g(\hz)). 
\end{equation*}
Uniqueness of $g$ then follows by \Cref{lem:exp-linear-independence} and injectivity of $F$. 
\end{proof}

We note that \Cref{lem:bijection-groups} alone does not establish disentanglement, i.e. equality between the true and learned attributes up to permutation and bit flip, but merely establishes a bijection between the groups. 
\clearpage
\section{Proof of Theorem~\ref{thm:full}: identification with full support}\label{app:proof-one}

In \Cref{sec:demixing}, we have shown that equality of $p(\vx)$ and $\hat p (\vx)$ implies existence of a bijection $g:\widehat A \to A$ between the learned and true support. As noted before, such a bijection alone does not imply disentanglement: there are $(2^k)!$ bijections $\{0,1\}^k \to \{0,1\}^k$, but only $k! \cdot 2^k$ disentangled maps. In this section, we show that $g$ is a disentangled map if $A = \{0,1\}^k$, i.e., all groups are observed.

\subsection{From a group bijection to attribute identification}

In the next lemma, we formalize an argument based on pairwise differences. Intuitively, matching all $2^k$ groups constrains how a single learned bit flip can change the true group.

\begin{lemma}[Full-support attribute correspondence]\label{lem:full-map}
Let $g:\cube\to\cube$ be a bijection satisfying $\widehat F(\hz)=F(g(\hz))$ for every $\hz\in\cube$. If the columns of both $\mW$ and $\hW$ are linearly independent, then $g$ has the form~\eqref{eq:map}, and $\Delta\widehat{\vw}_j=\pm\Delta\vw_{\pi(j)}$, with the sign determined by the bit orientation.
\end{lemma}
\begin{proof}
Fix a learned coordinate $j$ and any learned group with $\hat z_j=0$. Subtract the matched energy-vector equalities at $\hz$ and $\hz+\ve_j$:
\begin{equation}\label{eq:edge}
 \sum_{i=1}^k\bigl(g_i(\hz+\ve_j)-g_i(\hz)\bigr)\Delta\vw_i
 =\Delta\widehat{\vw}_j.
\end{equation}
Linear independence of $\Delta\vw_1,\ldots,\Delta\vw_k$ implies uniqueness of the coefficients in this expansion. This means that each $(g_i(\hz+\ve_j)-g_i(\hz))$ is constant in $\hz_{-j}$. Thus
\[
 a_i^{(j)}:=g_i(\hz+\ve_j)-g_i(\hz)\in\{-1,0,1\}
\]
 which does not depend on $\hz_{-j}$. Let $S_j=\{i:a_i^{(j)}\ne0\}$. Since $\Delta\widehat{\vw}_j\ne0$, this set is nonempty.

For each $i\in S_j$, the binary values force $g_i(\hz)=(1-a_i^{(j)})/2$ whenever $\hat z_j=0$. Consequently, $g$ maps all $2^{k-1}$ learned groups with $\hat z_j=0$ into a face with $|S_j|$ fixed true coordinates. This face contains only $2^{k-|S_j|}$ vertices. Injectivity requires $2^{k-1}\leq2^{k-|S_j|}$, hence $|S_j|\leq1$. Therefore $S_j=\{\pi(j)\}$ for some true coordinate $\pi(j)$, and~\eqref{eq:edge} gives
\[
 \Delta\widehat{\vw}_j=a_{\pi(j)}^{(j)}\Delta\vw_{\pi(j)}.
\]
Two learned coordinates cannot have the same $\pi(j)$, because their difference vectors would then be proportional, contradicting learned linear independence. Hence $\pi$ is a permutation. The binary endpoint values give $g_{\pi(j)}(\hz)=\hat z_j$ if $a_{\pi(j)}^{(j)}=1$, and $g_{\pi(j)}(\hz)=1-\hat z_j$ otherwise. These identities hold for every learned group and prove~\eqref{eq:map}.
\end{proof}

\subsection{Proof of Theorem~\ref{thm:full}}
\begin{proof}[Proof of Theorem~\ref{thm:full}]
Assumptions~\ref{ass:model}--\ref{ass:full} give $A=\cube$, so $\mathrm{Aff}(A)=\R^k$. We apply Lemma~\ref{lem:bijection-groups} to the learned model and the equality $\hp=p$. It gives learned linear independence and a bijection $g:\hA\to\cube$ preserving conditionals and probabilities. Since the learned group  space has exactly $2^k$ elements, this bijection forces $\hA=\cube$.

The assumptions of Lemma~\ref{lem:full-map} now hold. It shows that $\nu:=g$ is a disentangled map, together with the stated equalities of difference vectors. Combining this conclusion with~\eqref{eq:active} proves every equality in~\eqref{eq:identification}.
\end{proof}
\clearpage
\section{General criteria for disentanglement with partial support}\label{sec:general-criteria}
\providecommand{\R}{\mathbb{R}}
\providecommand{\cube}{\{0,1\}^k}
\providecommand{\bx}{\bm{x}}
\providecommand{\bz}{\bm{z}}
\providecommand{\bt}{\bm{t}}
\providecommand{\bw}{\bm{w}}
\providecommand{\bW}{\bm{W}}
\providecommand{\bM}{\bm{M}}
\providecommand{\bD}{\bm{D}}
\providecommand{\bzh}{\widehat{\bm{z}}}
\providecommand{\bwh}{\widehat{\bm{w}}}
\providecommand{\Wh}{\widehat{\bm{W}}}
\providecommand{\Dh}{\widehat{\bm{D}}}
\providecommand{\Fh}{\widehat{F}}
\providecommand{\Ah}{\widehat{A}}
\providecommand{\ph}{\widehat{p}}
The goal of this section is to broadly characterize when observing $p(\vx)$ on a \emph{partial support} $A \subsetneq \{0,1\}^k$ leads to disentanglement. We derive general conditions for such ``good'' supports (\Cref{app:transport,app:counterexample,app:characterization,app:rigidity}), give best- and worst-case examples of supports (\Cref{app:det-small,app:det-adversarial}), and show in \Cref{app:proof-two} how such supports arise via random sampling. 

\paragraph{Setting and notation.} Throughout this section, we assume that the true data-generating process satisfies \Cref{ass:model,ass:rank} with support $A\subseteq\cube$ and arbitrary positive probabilities on $A$. We use the affine maps $F(\bz) = \bw_0 + \bW\bz$ and $\Fh(\bzh) = \bwh_0 + \Wh\bzh$, defined on all of $\R^k$, write $\bW^\dagger := (\bW^\top\bW)^{-1}\bW^\top$ for the pseudoinverse of $\bW$, which satisfies $\bW^\dagger\bW = \bm{I}_k$ by Assumption~\ref{ass:rank}, and write $\bm{e}_i$ for the $i$th standard basis vector of $\R^k$.  
Finally, recall that under our model, $\hp(\cdot\mid\hz)=p(\cdot\mid\vz)$ if and only if $\widehat F(\hz)=F(\vz)$ for all $\hz,\vz \in \cube$ by \Cref{lem:exp-linear-independence}.

\subsection{The affine correspondence}
\label{app:transport}

We prove the following extended version of \Cref{prop:affine}:
\begin{proposition}[Affine correspondence]\label{prop:transport}
Under Assumptions~\ref{ass:model}, \ref{ass:rank}, and~\ref{ass:basis}, let $\ph$ be an exact learner. Define the affine map
\begin{equation}\label{eq:transport}
  T(\bzh) := \bW^\dagger\bigl(\Fh(\bzh) - \bw_0\bigr) = \bM\bzh + \bt,
  \quad \text{ where } \bM := \bW^\dagger\Wh, \quad \bt := \bW^\dagger(\bwh_0 - \bw_0).
\end{equation}
Then $T$ is invertible, maps $\Ah$ onto $A$ with $\ph(\cdot \mid \hz) = p(\cdot \mid T(\hz))$ for every $\bzh\in\Ah$, and satisfies $\Fh = F\circ T$ on $\R^k$. Consequently, for every $\bzh\in\cube$, the learned conditional $\ph(\cdot\mid\bzh)$ is the conditional of a true group if and only if $T(\bzh)\in\cube$, in which case $\ph(\cdot\mid\bzh) = p(\cdot\mid T(\bzh))$. Further, $T$ is unique. 
\end{proposition}
We call $T$ the \emph{affine correspondence} of the learner.
\begin{proof}
By Lemma~\ref{lem:bijection-groups}, there is a bijection $g\colon\Ah\to A$ with $\Fh(\bzh) = F(g(\bzh)) = \bw_0 + \bW g(\bzh)$ and $\ph(\cdot\mid\bzh) = p(\cdot\mid g(\bzh))$ for every $\bzh\in\Ah$. Applying $\bW^\dagger(\,\cdot - \bw_0)$ and using $\bW^\dagger\bW = \bm{I}_k$ gives $T = g$ on $\Ah$, so $T$ maps $\Ah$ onto $A$ with $\ph(\cdot\mid\bzh) = p(\cdot\mid T(\bzh))$. Hence the affine subspace $T(\R^k)$ contains $A$, and thus equals $\R^k$ by Assumption~\ref{ass:basis}. Hence, $T$ is invertible, and $\Ah = T^{-1}(A)$ affinely spans $\R^k$. This also implies that $T$ is unique.  

The affine maps $\Fh$ and $F\circ T$ agree on $\Ah$, as $\Fh(\bzh) = F(g(\bzh)) = F(T(\bzh))$ there, and hence on all of $\R^k$; comparing linear parts gives $\Wh = \bW\bM$. Finally, for $\bzh,\bz\in\cube$, \Cref{lem:exp-linear-independence}, $\Fh = F\circ T$, and injectivity of $F$ give $\ph(\cdot\mid\bzh) = p(\cdot\mid\bz)$ if and only if $T(\bzh) = \bz$.
\end{proof}
\begin{remark}[Extrapolation by geometric combination, relation to CRM]\label{rem:crm}
Let $\bzh^{(0)},\dots,\bzh^{(k)}\in\Ah$ be an affine basis of $\R^k$, which exists since $\Ah = T^{-1}(A)$ affinely spans $\R^k$, and write a new learned group as $\bzh = \sum_m\alpha_m\bzh^{(m)}$ with $\sum_m\alpha_m = 1$. Since $\log\ph(\bx\mid\bzh) = -\langle\Fh(\bzh),\bx\rangle$ up to normalization and $\Fh$ is affine,
\begin{equation}\label{eq:geometric}
  \ph(\bx\mid\bzh) \;\propto\; \prod_{m=0}^{k} \ph\bigl(\bx\mid\bzh^{(m)}\bigr)^{\alpha_m}.
\end{equation}
Thus, the conditional of an unseen group is a geometric combination of conditionals of observed groups. The same holds for any additive energy $\sum_i E_i(\bx, z_i)$, linear in $\bx$ or not, since $E_i(\bx, z_i) = E_i(\bx, 0) + z_i\bigl(E_i(\bx,1) - E_i(\bx,0)\bigr)$ is affine in a binary attribute $z_i$. With observed labels, as in \citet{mahajan2025compositional}, \eqref{eq:geometric} can be applied in the true attribute space: since the one-hot encoding $\sigma(\bz) := (1-z_1, z_1,\dots,1-z_k, z_k)$ is affine and injective in $\bz$, their discrete affine hull is $\mathrm{DAff}(A) = \mathrm{Aff}(A)\cap\cube$, which equals $\cube$ under Assumption~\ref{ass:basis}. With labels, an affine basis of observed groups thus suffices to extrapolate to every group. Without labels, the learner has to apply \eqref{eq:geometric} in the learned attribute space, and by \Cref{prop:transport}, the result is the conditional of a true group if and only if $T(\bzh)\in\cube$.
\end{remark}

\subsection{Affine spanning is not sufficient}
\label{app:counterexample}
\begin{figure}[ht]
\centering
\begin{tikzpicture}[x=1.65cm,y=1.35cm, font=\small]
\definecolor{trueblue}{RGB}{32,86,147}
\definecolor{learnedorange}{RGB}{171,68,20}
\draw[trueblue,thick,dashed] (0,0)--(0,1)--(1,1)--(1,0);
\draw[learnedorange,thick,densely dotted] (1,0)--(2,1)--(1,1);
\draw[black!65,thick] (0,0)--(1,0);
\draw[black!65,thick] (0,0)--(1,1);
\foreach \xx/\yy in {0/0,1/0,1/1}{\fill (\xx,\yy) circle (2.4pt);}
\draw[trueblue,thick,fill=white] (0,1) circle (3.5pt);
\draw[learnedorange,thick] (1.95,0.94)--(2.05,1.06) (1.95,1.06)--(2.05,0.94);
\node[below=3pt] at (0,0) {$(0,0)$};
\node[below=3pt] at (1,0) {$(1,0)$};
\node[above=3pt] at (1,1) {$(1,1)$};
\node[above=3pt,text=trueblue] at (0,1) {$(0,1)$};
\node[above=3pt,text=learnedorange] at (2,1) {$(2,1)$};
\node[anchor=west] at (2.6,0.9) {\textbullet\ Observed groups};
\node[anchor=west,text=trueblue] at (2.6,0.5) {$\circ$\ True unseen group};
\node[anchor=west,text=learnedorange] at (2.6,0.1) {$\times$\ Learned unseen group};
\end{tikzpicture}
\caption{\textbf{Two completions of the same observed groups.} Points show the total energy vector $\sum_i\vw_{i,z_i}$ in~\eqref{eq:square}. The models match at all three filled points but predict different missing conditionals.}
\label{fig:counterexample}
\end{figure}
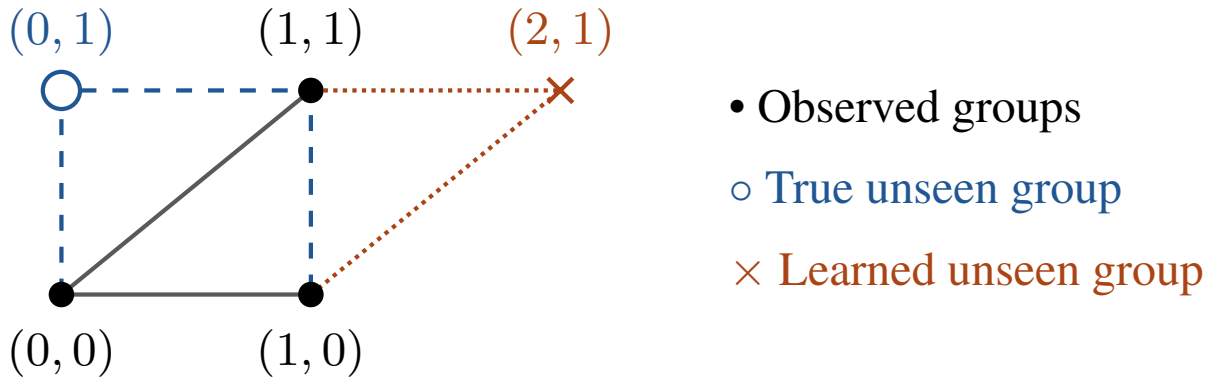

In \Cref{app:transport}, we have shown that if $T(\hz)$ lands in the hypercube, we can extrapolate the conditional of the unseen true group determined by $F(T(\hz))$. However, \Cref{ass:basis} does not necessarily guarantee this. To illustrate, we revisit the example from \Cref{sec:affine}:

\begin{example}
\label{ex:square}
Let $k=d=2$, set all $\vw_{i,0}=\widehat{\vw}_{i,0}=\vzero$, and take
\begin{equation}\label{eq:square}
\begin{aligned}
&\Delta\vw_1=(1,0),\quad \Delta\vw_2=(0,1),\quad && A=\{00,10,11\},\\
&\Delta\widehat{\vw}_1=(1,0),\quad \Delta\widehat{\vw}_2=(1,1),\quad && \hA=\{00,10,01\},
\end{aligned}
\end{equation}
with probability $1/3$ on each observed group. Learned $00,10,01$ have total energy vectors $(0,0),(1,0),(1,1)$, which are those of true $00,10,11$, so $\hp=p$. Assumptions~\ref{ass:rank} and~\ref{ass:basis} hold, and the correspondence is $T(\hz)=(\hat z_1+\hat z_2,\hat z_2)$, i.e.\ $\mM=\bigl(\begin{smallmatrix}1&1\\0&1\end{smallmatrix}\bigr)$ and $\vt=\vzero$. The unseen learned group $11=-00+10+01$ has affine coefficients $(-1,1,1)$, so extrapolating via ~\eqref{eq:geometric} gives
\[
\hp(\vx\mid 11) \propto p(\vx\mid 00)^{-1} p(\vx\mid 10) p(\vx\mid 11).
\]
This is a valid density with total energy vector $F(T(11))=(2,1)$. However, as illustrated in \Cref{fig:counterexample}, this density does not correspond to the true density of the unobserved group $01$. 
\end{example}

Thus, \Cref{ex:square} shows that although the partial support $A$ contains an affine basis, disentanglement still fails as the affine correspondence does not preserve the hypercube. 


\subsection{When is the affine correspondence a disentangled map?}
\label{app:characterization}
In the following lemma, we characterize all affine functions $f: \R^k \to \R$ which are binary-valued on the hypercube $\cube$: 
\begin{lemma}[Affine functions that are binary on the cube]
\label{lem:binary-affine}
An affine function $f:\mathbb R^k\to\mathbb R$ is binary-valued on $\cube$ if and only if
\begin{equation}\label{eq:binary-affine}
f\in\{0,\,1,\,z_1,\,1-z_1,\,\dots,\,z_k,\,1-z_k\}.
\end{equation}
Every other affine function is binary-valued on at most $\tfrac34\,2^k$ points of $\cube$; equivalently, $\Prob\{f(\vz)\in\{0,1\}\}\le 3/4$ for $\vz\sim\Unif(\cube)$.
\end{lemma}

\begin{proof}
Write $f(\vz)=\va^\top\vz+\beta$. If $a_i,a_j\neq0$ for some $i\neq j$, fix the remaining bits. The four values $\gamma,\gamma+a_i,\gamma+a_j,\gamma+a_i+a_j$ are not all binary: if the first three are, then $\gamma=0$ forces $a_i=a_j=1$ and $\gamma=1$ forces $a_i=a_j=-1$, so the fourth is $2$ or $-1$. Partitioning $\cube$ into these $2^{k-2}$ squares gives at most $3\cdot2^{k-2}$ binary values. If $\va=a_i\ve_i$ with $a_i\neq0$, then $f$ takes the values $\beta$ and $\beta+a_i$ on two halves of $\cube$; both are binary if and only if $f\in\{z_i,1-z_i\}$, and otherwise at most $2^{k-1}$ values are binary. If $\va=\vzero$, $f$ is binary everywhere on $\cube$ if $\beta\in\{0,1\}$ and nowhere otherwise.
\end{proof}
\Cref{lem:binary-affine} directly implies that every cube-preserving affine map is a disentangled map, i.e. a permutation up to bit flips:
\begin{corollary}[Cube-preserving affine maps]
\label{cor:cube-preserving}
If $T:\mathbb R^k\to\mathbb R^k$ is invertible affine with $T(\cube)\subseteq\cube$, then $T|_{\cube}$ is a disentangled map.
\end{corollary}

\begin{proof}
Each coordinate of $T$ is affine and binary on $\cube$, hence of the form~\eqref{eq:binary-affine}. An invertible linear part has no zero rows and no two proportional rows, so every coordinate of $T$ depends on exactly one input, and distinct coordinates on distinct inputs. Writing $\pi(i)$ for the coordinate that depends on $\hat z_i$ proves the claim.
\end{proof}
Finally, our results allow us to broadly characterize which affine correspondences result in disentanglement: 
\begin{proposition}[Characterization of disentangling correspondences]
\label{prop:characterization}
Under Assumptions~\ref{ass:model}, \ref{ass:rank}, and~\ref{ass:basis}, let $\hp$ be an exact learner with affine correspondence $T$. The following are equivalent:
\begin{itemize}
\item[(i)] $T(\cube)\subseteq\cube$;
\item[(ii)] every coordinate of $T^{-1}$ is binary-valued on $\cube$;
\item[(iii)] $T|_{\cube}$ is a disentangled map;
\item[(iv)] for every $\hz\in\cube$ there is $\vz\in\cube$ with $\hp(\cdot\mid\hz)=p(\cdot\mid\vz)$.
\end{itemize}
In this case, $\nu:=T|_{\cube}$ satisfies $\hp(\vx \mid \widehat\vz) = p(\vx \mid \nu(\hz))$ for all $\hz \in \cube$, $\nu(\hA)=A$, and $\hp({\hz})=p(\nu(\hz))$ for $\hz\in\hA$. $\nu$ maps the unseen learned groups $\cube\setminus\hA$ bijectively onto the unseen true groups $\cube\setminus A$, and $\Delta\widehat{\vw}_i=\pm\Delta\vw_{\pi(i)}$.
\end{proposition}

\begin{proof}
(i)$\Leftrightarrow$(ii): $T$ and $T^{-1}$ are bijections of $\mathbb R^k$ and $\cube$ is finite, so $T(\cube)\subseteq\cube$ iff $T(\cube)=\cube$ iff $T^{-1}(\cube)=\cube$ iff $T^{-1}(\cube)\subseteq\cube$.
(i)$\Rightarrow$(iii) is Corollary~\ref{cor:cube-preserving}, and (iii)$\Rightarrow$(i) is immediate. (i) $\Leftrightarrow$ (iv) is the final claim of \Cref{prop:transport}. 

For the implications, take (iv) with $\vz=\nu(\hz)$. On $\hA$, $\nu=g$ by the proof of \Cref{prop:transport}, which gives $\nu(\hA)=A$ and the matching probabilities. By (iii), the linear part of $T$ satisfies $\mM\ve_i=c_i\ve_{\pi(i)}$, with $c_i=1$ if $\tau_i$ is the identity and $c_i=-1$ if it is a flip. \Cref{prop:transport} then gives $\Delta\widehat{\vw}_i=\hW\ve_i=\mW\mM\ve_i=c_i\Delta\vw_{\pi(i)}$.
\end{proof}

In particular, \emph{an exact linear AED extrapolates every learned group to some true group if and only if it is disentangled}: correct extrapolation with mixed attributes is impossible.

\subsection{Sufficiency and necessity of a rigid support}
\label{app:rigidity}
\Cref{prop:characterization} now allows us to formulate a sufficient condition for disentanglement and extrapolation on the support level. 
Recall \Cref{def:rigid-support} of a rigid support. 
First, we show that rigidity of a support $A$ implies that it contains an affine basis:
\begin{lemma}[Rigidity and affine spanning]\label{lem:rigid-basic}
Every rigid set affinely spans $\mathbb R^k$. 
\end{lemma}
\begin{proof}
Suppose $A$ lies in a hyperplane $\{\vz:\va^\top\vz=\beta\}$ with $\va\neq\vzero$, and pick $i$ with $a_i\neq0$. For $c\in\mathbb R$, the affine function $f_c(\vz):=z_i+c(\va^\top\vz-\beta)$ equals $z_i$ on $A$ and is therefore binary on $A$. Choose $c\notin\{0,-1/a_i,-2/a_i\}$. If $\va$ has a second nonzero entry $a_j$, then $f_c$ has the two nonzero coefficients $1+ca_i$ and $ca_j$. Otherwise $\va=a_i\ve_i$ and $f_c=(1+ca_i)z_i-c\beta$ has a single coefficient outside $\{0,1,-1\}$. In both cases $f_c$ is not in~\eqref{eq:binary-affine}, so $A$ is not rigid.
\end{proof}

For rigid supports, we have the following corollary of \Cref{prop:characterization}:

\begin{corollary}[Rigid supports enable disentanglement]
\label{cor:rigid}
Under Assumptions~\ref{ass:model} and \ref{ass:rank}, if $A$ is rigid, then for any positive probabilities on $A$, every exact learner satisfies the equivalent conditions of Proposition~\ref{prop:characterization}, and hence extrapolates and disentangles.
\end{corollary}

\begin{proof}
By \Cref{lem:rigid-basic}, $A$ affinely spans $\R^k$, so \Cref{prop:transport} applies. Every coordinate of $T^{-1}$ is binary on $A$ by \Cref{prop:transport}, hence on $\cube$ by rigidity. This is condition (ii) of  \Cref{prop:characterization}.
\end{proof}
In the following proposition, we show that support rigidity is a necessary criterion for disentanglement:
\begin{proposition}[Necessity of rigidity]\label{prop:rigid-criterion}
Let the true distribution satisfy \Cref{ass:model,ass:rank} with support $A$ and any positive probabilities on $A$.

 If $A$ is not rigid, there exists an exact learner and a learned group  $\hz^\ast\in\cube\setminus\hA$ such that $\hp(\cdot\mid\hz^\ast)\neq p(\cdot\mid\vz)$ for every $\vz\in\cube$. In particular, no map $\nu:\cube\to\cube$, disentangled or not, satisfies $\hp(\vx \mid \hz) = p(\vx \mid \nu(\hz) )$ for all $\hz \in \cube$. 
\end{proposition}

\begin{proof}
Let $f(\vz)=\va^\top\vz+\beta$ be binary on $A$ but not on $\cube$. A constant $f$ that is binary on the nonempty set $A$ is $0$ or $1$, so $f$ is not constant; pick $i$ with $a_i\neq0$. Let $S$ replace the $i$th coordinate by $f$:
\[
S(\vz):=\vz+\bigl(f(\vz)-z_i\bigr)\ve_i .
\]
Its linear part $\mI+\ve_i(\va-\ve_i)^\top$ has determinant $a_i\neq0$, so $S$ is invertible affine, and $S(A)\subseteq\cube$. Write $T:=S^{-1}$, $T(\hz)=\mM\hz+\vt$. Define a learned model on $\hA:=S(A)\subseteq\cube$ by $\hp({\hz}):=p({T(\hz)})$ and any energy vectors with $\widehat{\vw}_0=\vw_0+\mW\vt$ and $\hW=\mW\mM$, for example $\widehat{\vw}_{1,0}=\vw_0+\mW\vt$, $\widehat{\vw}_{j,0}=\vzero$ for $j\ge2$, and $\widehat{\vw}_{j,1}=\widehat{\vw}_{j,0}+\mW\mM\ve_j$. Then
\[
\widehat F(\hz)=\widehat{\vw}_0+\hW\hz=\vw_0+\mW(\mM\hz+\vt)=F\bigl(T(\hz)\bigr)\qquad(\hz\in\mathbb R^k).
\]
Since $T$ maps $\hA$ bijectively onto $A$, the learned probabilities are positive and sum to one, $\hp(\cdot\mid\hz)=p(\cdot\mid T(\hz))$ for $\hz\in\hA$, and summing over $\hA$ gives $\hp=p$.

  The $i$th coordinate of $S$ is $f$, which is not binary on $\cube$, so $S(\cube)\not\subseteq\cube$. Since $S,T$ are bijections and $\cube$ is finite, also $T(\cube)\not\subseteq\cube$: some $\hz^\ast\in\cube$ has $\vu:=T(\hz^\ast)\notin\cube$, and $\hz^\ast\notin\hA$ because $T(\hA)=A\subseteq\cube$. Its learned conditional has total energy vector $F(\vu)$, which differs from $F(\vz)$ for every $\vz\in\cube$ by injectivity of $F$. Hence $\hp(\cdot\mid\hz^\ast)\neq p(\cdot\mid\vz)$ by Lemma~\ref{lem:exp-linear-independence}.
\end{proof}

A natural question is whether rigidity of a support can be guaranteed without knowing its structure, i.e., by the number of observed groups alone. Below, we describe so-called ``best-case'' rigid supports of size $k+2$, and ``worst-case'' non-rigid supports of exponential size.

\subsection{A ``best-case'' support with $k+2$ groups}
\label{app:det-small}
In this subsection, we show existence of a ``best-case'' support with just $k+2$ groups which enables disentanglement. Intuitively, our result implies that $k+2$ groups are sufficient for disentanglement and compositional generalization if the groups can be somehow chosen \emph{optimally}. In the following proposition, we additionally show that no support smaller than $k+2$ groups, however optimally chosen, can enable disentanglement. 
\begin{proposition}[Best-case support]\label{prop:small-rigid}
Let $k\ge2$ and $A^\ast:=\{\vzero,\ve_1,\dots,\ve_k,\vone\}$.
\begin{enumerate}
\item[(a)] $A^\ast$ is rigid. Consequently, if the training support is $A^\ast$, every exact  learner is disentangled and extrapolates correctly to all unseen groups.
\item[(b)] No set of at most $k+1$ groups is rigid. Hence $k+2$ is the minimum size of a rigid support.
\end{enumerate}
\end{proposition}
If we recall \Cref{ex:square}, for $k=2$, \Cref{prop:small-rigid} reiterates that all \emph{four} groups have to be observed for disentanglement, cf. \Cref{fig:counterexample} for how a ``square'' additive energy model can be completed into a skewed parallelogram if not all groups are observed.
\begin{proof}
(a) Let $f(\vz)=\va^\top\vz+\beta$ be binary on $A^\ast$. Replacing $f$ by $1-f$ if necessary, assume $f(\vzero)=\beta=0$. Then $a_i=f(\ve_i)\in\{0,1\}$ for every $i$, and $f(\vone)=\sum_ia_i\in\{0,1\}$ allows at most one $a_i=1$. Thus $f=0$ or $f=z_i$ for some $i$, both binary on $\cube$. The consequence follows from \Cref{cor:rigid}.

(b) If $|A|\le k+1$ and $A$ does not affinely span $\mathbb R^k$, it is not rigid by Lemma~\ref{lem:rigid-basic}. Otherwise $A$ consists of exactly $k+1$ affinely independent groups. Each of the $2^{k+1}$ assignments of binary values to these groups determines a unique affine function that is binary on $A$. Only the $2k+2$ distinct functions in~\eqref{eq:binary-affine} are binary on $\cube$, and $2^{k+1}>2k+2$ for $k\ge2$.
\end{proof}

\begin{remark}
The optimal support $A^\ast$ in \Cref{prop:small-rigid} contains the ``zero'' group, each group where exactly one attribute is one, and the ``one'' group where all attributes are on. 
Intuitively, \Cref{prop:small-rigid} seems to suggest an optimal sampling method for the support: sample a group $\vv$, its $k$ neighbors obtained by a coordinate-wise bit flip, and its complete opposite. However, numerical enumeration shows that supports of this structure are not the only rigid supports of size $k+2$. 
\end{remark}

\begin{remark}[Comparison with compositional generalization under observed labels]
When the attributes are observed, we discuss in \Cref{rem:crm} how the discrete affine hull is $\DAff(A)=\operatorname{Aff}(A)\cap\cube$. In particular, any affine basis of $k+1$ groups already admits extrapolation to every unseen group \citep{mahajan2025compositional}. \Cref{prop:small-rigid}(b) again implies that the unlabeled case is different: although the minimal support is of the same order $\mathcal{O}(k)$, at least one additional group is always necessary. In the following section, we show that \emph{exponentially many} additional groups might be necessary for unsupervised extrapolation if the support is chosen adversarially. 
\end{remark}

\subsection{A worst-case support with exponentially many groups}
\label{app:det-adversarial}
We now construct a worst-case support, i.e. the largest support that does not guarantee disentanglement, for every number of attributes $k$. In particular, we show that disentanglement and subsequent extrapolation can fail for an adversarially chosen support even if \emph{three quarters} of all groups are observed. This implies that if a learner has no knowledge of the support beyond the number of groups, no guarantees for disentanglement can be given until more than $3 \cdot 2^{k-2}$ groups are observed. 

\begin{proposition}[Adversarial support]\label{prop:pair-exclusion}
Let $k\ge2$ and consider the following supports:
\[
A_{12}:=\{\vz\in\cube:(z_1,z_2)\neq(0,1)\},\qquad
\hA_{12}:=\{\hz\in\cube:(\hat z_1,\hat z_2)\neq(1,1)\}.
\]
Then $|A_{12}|=3\cdot2^{k-2}$, and $A_{12}$ contains an affine basis of $\mathbb R^k$. Let the true data distribution satisfy \Cref{ass:model,ass:rank} with support $A_{12}$ and any positive group  probabilities. Define $T(\hz):=\hz+\hat z_2\ve_1$ and a learned linear AED on support $\hA_{12}$ by
\[
\widehat{\vw}_{i,t}:=\vw_{i,t}\ \ (i\neq2,\ t\in\{0,1\}),\qquad
\widehat{\vw}_{2,0}:=\vw_{2,0},\qquad
\widehat{\vw}_{2,1}:=\vw_{2,1}+\Delta\vw_1,\qquad
\hp({\hz}):=p({T(\hz)}) .
\]
Then:
\begin{enumerate}
\item[(a)] $\hp=p$ everywhere on $\mathcal X$;
\item[(b)] for every unseen learned group, i.e., $\hat z_1=\hat z_2=1$, the conditional $\hp(\cdot\mid\hz)$ is not the conditional of any true group;
\item[(c)] no learned group has the conditional of any of the $2^{k-2}$ unseen true groups, i.e., those with $(z_1,z_2)=(0,1)$.
\end{enumerate}
\end{proposition}
\begin{proof}
The pair $(z_1,z_2)$ takes three of its four values on $A_{12}$ and the rest of the coordinates is not constrained, so $|A_{12}|=3\cdot2^{k-2}$. The groups $\vzero,\ve_1,\ve_1+\ve_2,\ve_3,\dots,\ve_k$ lie in $A_{12}$, and their differences from $\vzero$ are linearly independent, thus $A_{12}$ contains an affine basis of $\R^k$.

Only the energy vectors of attribute~2 change, and $\widehat{\vw}_{2,\hat z_2}=\vw_{2,\hat z_2}+\hat z_2\Delta\vw_1$. Hence
\[
\widehat F(\hz)=F(\hz)+\hat z_2\Delta\vw_1=\vw_0+\mW(\hz+\hat z_2\ve_1)=F\bigl(T(\hz)\bigr)\qquad(\hz\in\mathbb R^k).
\]
The map $T$ is linear and invertible with inverse $S(\vz)=\vz-z_2\ve_1$. On $A_{12}$, $S$ sends $(z_1,z_2)\in\{00,10,11\}$ to $(z_1-z_2,z_2)\in\{00,10,01\}$ and leaves the other bits unchanged. Thus $T$ maps $\hA_{12}$ bijectively onto $A_{12}$, the learned probabilities are positive and sum to one, and $\hp(\cdot\mid\hz)=p(\cdot\mid T(\hz))$ for $\hz\in\hA_{12}$. Summing gives~(a).

If $\hat z_1=\hat z_2=1$, then $T(\hz)_1=2$. By injectivity of $F$, $F(T(\hz))\neq F(\vz)$ for every $\vz\in\cube$, and distinct total energy vectors give distinct densities (cf. \Cref{lem:exp-linear-independence}). This proves~(b). For~(c), a seen learned group has the conditional of $T(\hz)\in A_{12}$, which is a seen true group; the same distinctness argument excludes every group with $(z_1,z_2)=(0,1)$. An unseen learned group is covered by~(b).
\end{proof}

We now briefly show that the size of the adversarial support constructed in \Cref{prop:pair-exclusion} is the largest possible: 
\begin{proposition}[$3\cdot2^{k-2}$ is the largest adversarial support]\label{prop:three-quarters}
Every $A\subseteq\cube$ with $|A|>3\cdot2^{k-2}$ is rigid. For $k\ge3$ and every $m$ with $k+2\le m\le3\cdot2^{k-2}$, there are both rigid and non-rigid supports of size $m$ that affinely span $\mathbb R^k$.
\end{proposition}
\begin{proof}
If an affine $f$ is binary on $A$ but not on $\cube$, Lemma~\ref{lem:binary-affine} gives $|A|\le|\{\vz\in\cube:f(\vz)\in\{0,1\}\}|\le\tfrac34\,2^k$. For the second claim, observe that supersets of $A^\ast$ are rigid. Subsets of $A_{12}$ containing the affine basis from the proof of Proposition~\ref{prop:pair-exclusion} span $\mathbb R^k$ and are not rigid.
\end{proof}
Hence, the number of observed groups guarantees disentanglement only if it exceeds  $3\cdot2^{k-2}$. Below this threshold, disentanglement depends on which groups are present. In \Cref{thm:random}, such guarantee is achieved by random sampling of the support: a large enough uniformly sampled support is rigid with high probability.
\newpage

\section{Proof of Theorem~\ref{thm:random}: Identification \& extrapolation with partial random support}\label{app:proof-two}
We prove the following precise version of Theorem~\ref{thm:random}.

\begin{theorem}[Precise version of Theorem~\ref{thm:random}]\label{thm:random-precise}
Let the true data-generating process satisfy Assumptions~\ref{ass:model} and~\ref{ass:rank}. Let $0<\delta<1$, and let
\begin{equation}\label{eq:counts}
 B=1+\left\lceil \max\{4k,8 \log(2/\delta)\}  \right\rceil,\qquad
 L=\left\lceil\frac{(k+1)\log 2+\log(2/\delta)}{\log(4/3)}\right\rceil.
\end{equation}
Form the support $A$ by $m\geq B+L$ i.i.d. uniform draws from $\{0,1\}^k$. Then, with probability at least $1-\delta$, $A$ is rigid. Consequently, for any positive probabilities on $A$, every exact learner satisfies the conclusions of Theorem~\ref{thm:random}. 
\end{theorem}
By Corollary~\ref{cor:rigid}, it suffices to show that, with probability at least $1-\delta$, the random support contains an affine basis and is rigid (as in Definition~\ref{def:rigid-support}, i.e. every affine function binary on $A$ is also binary on the whole hypercube). We will show this by proving that $B$ uniform draws suffice for $A$ to contain an affine basis with probability at least $1-\delta/2$. Conditioning on this basis, showing rigidity of $A$ then reduces to analyzing the only $2^{k+1}$ distinct affine binary functions on the basis, and showing that after $L$ additional draws, with probability at least $1-\delta/2$, every ``bad'' affine function among them is discovered. Note that by definition of rigidity (\Cref{def:rigid-support}), any superset of a rigid support is also rigid. Thus, evidently, the guarantee holds for any number of sampled groups greater or equal to $B+L$. 

Let $Z^{(1)},\ldots,Z^{(B+L)}$ be the independent uniform draws from $\cube$ in Theorem~\ref{thm:random-precise}, so that $A=\{Z^{(1)},\ldots,Z^{(B+L)}\}$. We call the first $B$ draws the \emph{basis block} and the last $L$ draws the \emph{validation block}. In \Cref{app:basis-block}, we show that the first $B$ draws contain an affine basis with high probability. In \Cref{app:validation-block}, we show how conditioned on the affine basis, the next $L$ draws establish rigidity with high probability. We combine both results in \Cref{app:proof-two-combined} to prove \Cref{thm:random-precise}.
 
\subsection{Random support contains an affine basis}\label{app:basis-block}
 
\begin{lemma}\label{lem:basis}
Let $0<\eta<1$ and $n \geq \max \{ 4k,8 \log (1/\eta) \}$. Then, with probability at least $1-\eta$, $n+1$ i.i.d. uniform draws from $\cube$ contain an affine basis of $\R^k$.  
\end{lemma}
\begin{proof}
Denote by $D_t$ the affine dimension of $Z^{(1)},...,Z^{(t)}$ (the first $t$ sampled groups). It holds that $D_1 = 0$ (affine dimension of one point), and adding a new point either leaves the affine hull unchanged (if the point lies in it) or increases the affine dimension exactly by one (otherwise). Hence, $n +1$ draws contain an affine basis if and only if at least $k$ of the $n$ draws $Z^{(2)},...,Z^{(n+1)}$ increase the dimension, i.e. iff $D_{n+1} = k$. 

First, we show that each new draw increases the affine dimension with probability at least $1/2$. Let $t \geq 2$ with $D_{t-1} < k$.  Since the draws $Z^{(1)},...,Z^{(t-1)}$ do not affinely span $\R^k$, their affine hull $S$ is a proper affine subspace of $\R^k$, and such a proper affine subspace contains at most $2^{k-1}$ vertices of $\cube$. Since the draws are i.i.d., $Z^{(t)}$ is uniform on $\cube$ and independent of the earlier draws. Hence
\begin{equation}\label{eq:prob-identity}
    \Prob(D_t = D_{t-1}+1 \mid Z^{(1)},...,Z^{(t-1)}) = 1 - \frac{|S \cap \cube |}{2^k} \geq \frac{1}{2}.
\end{equation}
We observe however that although the draws are independent, the affine dimension increases are not, since their probabilities depend on the affine hull of the previous draws. We thus need to relate the dimension increases to an i.i.d. process. \eqref{eq:prob-identity} and a standard coupling argument show that $D_{n+1}$ stochastically dominates the random variable $\min \{k,H\}$, where $H \sim \Bin(n,1/2)$, and thus 
\begin{equation*}
    \Prob(D_{n+1} < k) \leq \Prob(H \leq k-1).
\end{equation*}
By Hoeffding's inequality, $H$, as a sum of $n$ independent variables, satisfies $\Prob(H \leq \E[H] - s) \leq \exp(-2s^2/n)$ for all $s > 0$. We have $\E[H] = n/2$, and choosing $n \geq 4k$ gives $k-1 < n/4$. Finally, we choose $s = n/4$ to obtain
\begin{equation*}
    \Prob(D_{n+1} < k) \leq \Prob(H \leq n/2 - n/4) \leq \exp(-n/8) \leq \eta,
\end{equation*}
where we have used $n \geq 8 \log (1/\eta)$. 
\end{proof}
 
\subsection{A random support is rigid}\label{app:validation-block}
In this subsection, we show that on the event that the $B$ draws contain an affine basis, certifying rigidity of $A$ reduces to checking finitely many candidate affine functions, and that the chance of a ``bad'' such function surviving $L$ validation draws falls exponentially in $L$. We prove the following lemma:
\begin{lemma}[Validation block]\label{lem:validation}
Denote by $E_1$ the event that the basis block samples $Z^{(1)},...,Z^{(B)}$ contain an affine basis. Then
\begin{equation*}
    \Prob(A \text{ is not rigid} \mid E_1) \leq 2^{k+1} \left( \frac{3}{4}\right)^L.
\end{equation*}
\end{lemma}
\begin{proof}
Assume $E_1$ holds. Fix an affine basis $\vz^{(0)},...,\vz^{(k)}$ depending only on the basis block samples $Z^{(1)},...,Z^{(B)}$. Let $\mathcal{F}$ be the set of affine functions $f: \R^k \to \R$ which are binary on the affine basis. We call $f \in \mathcal{F}$ \emph{bad} if it is not binary on the whole hypercube $\cube$. We observe that since any affine function on $\R^k$ is uniquely determined by its values on an affine basis, and all functions in $\mathcal{F}$ are binary on the basis, $| \mathcal{F} | = 2^{k+1}$. Since $A$ contains the basis, if $A$ is not rigid, some bad affine function $f \in \mathcal{F}$ is binary on $A$, and in particular on all validation draws.  Fix a bad $f \in \mathcal{F}$. By \Cref{lem:binary-affine}, $f$ is binary on at most $\frac{3}{4}2^k$ points of the hypercube. Since the $L$ draws are i.i.d. uniform and independent of the $B$ draws, each of them lands on the points where $f$ is binary with probability at most $3/4$. Thus, all $L$ validation draws do so with probability at most $(3/4)^L$. A union bound over at most $2^{k+1}$ bad functions in $\mathcal{F}$ finalizes the claim. 
\end{proof}
 
\subsection{Proof of \Cref{thm:random-precise}}\label{app:proof-two-combined}
\begin{proof}[Proof of Theorem~\ref{thm:random-precise}]
Consider the event
\begin{align*}
    E_1 = &\{\text{the basis block contains an affine basis} \}.
\end{align*}
We apply \Cref{lem:basis} with $\eta = \delta/2$ and $n = B-1$. We have 
\begin{equation*}
    \Prob(E^c_1 \cup \{A \text{ not rigid} \}) \leq \Prob(E^c_1) + \Prob(A \text{ not rigid}\mid E_1) \leq \delta/2 + 2^{k+1}\left( \frac{3}{4} \right)^L \leq \delta,
\end{equation*}
where we have used \Cref{lem:basis} for the first term, and \Cref{lem:validation} for the second term, and the choice of $L$ in \eqref{eq:counts}, which gives $2^{k+1} \left(\frac{3}{4} \right)^L \leq \delta /2$. 

Hence, with probability at least $1-\delta$, $A$ satisfies \Cref{ass:basis} and is rigid. On this event, \Cref{cor:rigid} applies for any positive probabilities on $A$ and for every exact learner. 
\end{proof}

\begin{remark}[Sampling without replacement]
    The guarantee also holds if $A$ is a uniformly random subset of $\cube$ of size $m \leq 2^k$. Indeed, by symmetry of the uniform distribution over the permutations of $\cube$, the set of distinct outcomes of $m$ independent uniform draws is, conditional on its size $j$, a uniformly random $j$-subset. Adding $m-j$ further groups, chosen uniformly among the remaining ones, yields a uniformly random $m$-subset containing it. Since containing an affine basis and rigidity are properties preserved under adding groups, the failure probability can only decrease. 
\end{remark}
\clearpage
\section{Identification \& extrapolation under orthogonality}\label{app:det-orthogonal}
In this section, we show that disentanglement under \emph{any} affinely spanning support becomes possible if the underlying energy vectors can be assumed orthogonal, and this information is given to the learner. If the latter is not true, i.e. the learner does not know that the true energy differences are orthogonal, our \Cref{ex:square} still applies and \Cref{prop:pair-exclusion} implies that $> 3 \cdot 2^{k-2}$ observed groups are necessary to guarantee disentanglement if the support structure is not known. The situation however changes if the learner is also restricted to orthogonal difference vectors.

\begin{assumption}[Orthogonal differences]\label{ass:orth} The energy difference vectors are orthogonal, i.e. 
$\Delta\vw_i=s_i\vu_i$ for orthonormal $\vu_1,\dots,\vu_k\in\mathbb R^d$ and positive norms $\vs=(s_1,\dots,s_k)\in(0,\infty)^k$.
\end{assumption}

Assumption~\ref{ass:orth} implies Assumption~\ref{ass:rank}. We call a learned linear AED \emph{orthogonal} if its difference vectors $\Delta\widehat{\vw}_1,\dots,\Delta\widehat{\vw}_k$ are pairwise orthogonal. The class of orthogonal learners thus contains the true model.

\begin{theorem}[Orthogonal identification from an affine basis]\label{thm:orth}
There is a Lebesgue-null set $N_k\subset(0,\infty)^k$, depending only on $k$, with the following property. Let the true process satisfy \Cref{ass:model,ass:basis} and Assumption \ref{ass:orth} with $\vs\notin N_k$. Then every orthogonal exact learner admits a disentangled map $\nu$ satisfying $\hp(\vx \mid \hz) = p(\vx \mid \nu(\hz) )$ for all $\hz \in \cube$. Thus, we have $\Delta\widehat{\vw}_i=\pm\Delta\vw_{\pi(i)}$ as in  \Cref{thm:full}.
\end{theorem}

\begin{proof}
Let $\hp$ be an orthogonal exact learner. Since Assumption \ref{ass:orth} implies \Cref{ass:rank}, \Cref{prop:transport} applies, and the affine correspondence $T(\hz) = \mM \hz + \vt$ is invertible, maps $\hA$ onto $A$ and satisfies $\widehat F = F \circ T$, giving $\hW = \mW \mM$. Further, $\hA = T^{-1}(A)$ affinely spans $\R^k$ by \Cref{ass:basis}.

Fix an affine basis $\hz^{(0)},...,\hz^{(k)}$ of $\R^k$ contained in $\hA$. Then $T$ is determined by the images $T(\hz^{(m)}) \in A \subseteq \cube$. There are finitely many choices of $k+1$ points in $\cube$ and of their images in $\cube$, so $\mM$ lies in a finite set $\mathcal{M}_k$ that depends only on $k$, namely the set of linear parts of invertible affine maps that send some binary affine basis into $\cube$. 

Under Assumption \ref{ass:orth}, $\mW^\top \mW = \operatorname{diag}(s_1^2,\dots,s_k^2)$, so $\hW^\top \hW = \mM^\top \mW^\top \mW \mM$ has entries 
\[
\bigl(\hW^\top\hW\bigr)_{jl}=\sum_{r=1}^ks_r^2M_{rj}M_{rl}=:q^{\mM}_{jl}(\vs).
\]
We call $\mM$ a monomial matrix if each row and each column has exactly one nonzero entry. If every row of an invertible $\mM$ has at most one nonzero entry, each row has exactly one, and since no column vanishes, each column has exactly one. Hence, $\mM$ is monomial. Therefore, if an invertible $\mM$ is not monomial, some row $r$ has nonzero entries $M_{rj}$ and $M_{rl}$ with $j\neq l$. Then $q^{\mM}_{jl}$ is a nonzero polynomial, since its coefficient of $s_r^2$ is nonzero, and its zero set is Lebesgue-null. Let $N_k$ be the union of these zero sets over the finitely many non-monomial $\mM\in\mathcal M_k$. For $\vs\notin N_k$, an orthogonal learner has diagonal $\hW^\top\hW$, so $\mM$ is monomial.

Write $\mM\ve_j=c_j\ve_{\pi(j)}$ with $c_j\neq0$ and a permutation $\pi$, so that $T(\hz)_{\pi(j)}=t_{\pi(j)}+c_j\hat z_j$ depends only on $\hat z_j$. This coordinate is binary on $\hA$, since $T(\hA) = A \subseteq \cube$, and $\hat z_j$ takes both values $0$ and $1$ on $\hA$. 
Hence $t_{\pi(j)}$ and $t_{\pi(j)}+c_j$ are both binary, so the $\pi(j)$th coordinate of $T$ is binary on $\cube$. Thus we have $T(\cube) \subseteq \cube$, and all statements of \Cref{prop:characterization} hold: $\nu \coloneqq T|_{\cube}$ is a disentangled map, and $\Delta\widehat{\vw}_j=\pm\Delta\vw_{\pi(j)}$. 
\end{proof}

Since the null set $N_k$ in \Cref{thm:orth} does not depend on the support, for generic norms (e.g., $\vs$ drawn from any distribution with a Lebesgue density) the guarantee holds simultaneously for every support that contains an affine basis. In particular, any $k+1$ affinely independent groups suffice, whereas without orthogonality at least $k+2$ well-chosen groups are needed (\Cref{prop:small-rigid}). Thus, the more structured orthogonal case matches the supervised setting, where an affine basis already suffices for extrapolation (Remark~\ref{rem:crm}). The adversarial support of \Cref{prop:pair-exclusion} and \Cref{fig:counterexample} is no longer possible: the corresponding learner satisfies $\langle\Delta\widehat{\vw}_1,\Delta\widehat{\vw}_2\rangle=\|\Delta\vw_1\|^2\neq0$, so it is not orthogonal. Hence, orthogonality enables disentanglement and compositional generalization from \emph{any} collection of affinely spanning groups. This provides theoretical support for recent findings that orthogonality benefits compositional generalization \citep{uselis2026compositional}.

\section{Simulations}\label{app:simulations}We illustrate our theory with a simple finite-sample experiment. We fit a linear AED by maximum likelihood, and show that it recovers the unseen groups on a rigid support, and can fit the data equally well yet extrapolate incorrectly on a non-rigid support.

\paragraph{Setup.}
Let $\mathcal{X}$ be the unit ball in $\mathbb{R}^3$ and $k=d=3$. We let the true model have orthogonal energy differences with $\|\Delta w_i\|=20$ and $\|w_0\|=10$. We consider the rigid support $A^\ast$ (\Cref{prop:small-rigid}) and the
non-rigid support $A_{12}$ (\Cref{prop:pair-exclusion}), with $p(z)=1/|A|$, and draw $20$ training sets of $n=6000$ unlabeled
samples from $p(x)$ for each.

\paragraph{Learner.}
We fit the learned linear AED with parameters $\hat w_0$, $\widehat W$ and weights $\hat p_{\hat z}\ge 0$ on all
$2^k$ groups. Thus, the learner knows $k$, but neither the group of any sample nor $|A|$. On the unit ball, the partition function computes 
\begin{equation*}
  Z(z)=\int_{\mathcal{X}}e^{-\langle F(z),x\rangle}\,dx=4\pi\,\frac{\kappa\cosh\kappa-\sinh\kappa}{\kappa^{3}},
  \qquad \kappa=\|F(z)\|,
\end{equation*}
so the likelihood is available in closed form. We maximize the likelihood by EM. The E-step computes the responsibilities
$r_{n\hat z}\propto\hat p_{\hat z}\,\hat p(x_n\mid\hat z)$. The M-step sets $\hat p_{\hat z}=\frac1n\sum_n r_{n\hat z}$ and
\begin{equation*}
  (\hat w_0,\widehat W)\in\arg\max\ \sum_{\hat z}\hat p_{\hat z}\Big[-\big\langle\hat F(\hat z),\bar x_{\hat z}\big\rangle
  -\log\hat Z(\hat z)\Big],\qquad \bar x_{\hat z}=\frac{\sum_n r_{n\hat z}\,x_n}{\sum_n r_{n\hat z}}.
\end{equation*}
This is a concave problem in $(\hat w_0,\widehat W)$ that we solve with L-BFGS. We run EM from $25$ random
starts\footnote{Each start sets $\hat F(0),\hat F(e_1),\dots,\hat F(e_k)$ to $k+1$ random component energy vectors of
an unconstrained $2^k$-component mixture fitted to the same data.} and keep the run with the highest training
likelihood.

\paragraph{Metrics.}
For every run we report the held-out log-likelihood gap $\frac1N\sum_{t}\log\big(p(x_t)/\hat p(x_t)\big)$ on
$N=50{,}000$ new samples from $p$, and the extrapolation error
$\mathrm{err}=\max_{z\in\{0,1\}^k\setminus A}\min_{\hat z\in\{0,1\}^k}\|F(z)-\hat F(\hat z)\|/\|\Delta w_1\|$, which is
zero exactly when every unseen conditional $p(\cdot\mid z)$ is among the learned ones. A run is correct if
$\mathrm{err}<0.25$.

\begin{figure}[t]
  \centering
  \includegraphics{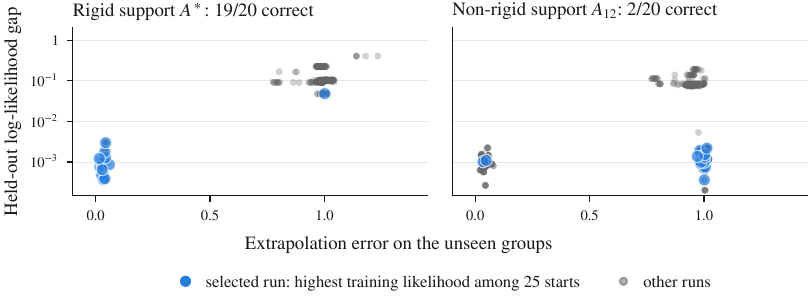}
  \caption{EM from random starts on a rigid and on a non-rigid support ($k=d=3$, $n=6000$). Each dot is one EM run,
  $25$ on each of $20$ training sets.}
  \label{fig:em-restarts}
\end{figure}

\paragraph{Results.}
On $A^\ast$ (Figure~\ref{fig:em-restarts}, left), the runs that fit the data are exactly those that extrapolate
correctly: $14\%$ of the $500$ runs reach a gap below $10^{-2}$, all with $\mathrm{err}\le 0.06$, and all other runs are stuck in poor 
local optima of EM. The selected run is correct on $19$ of $20$ training sets. On the
remaining training set, no start reached the good optimum. On $A_{12}$ (right), $61\%$ of the runs reach a gap below $10^{-2}$, but only $34\%$ of these are correct, and the selected run is correct on $2$ of $20$ training sets. The incorrect ones have high extrapolation error 
$\mathrm{err}\approx 1$.










\end{document}